\documentclass[10pt,twocolumn,letterpaper]{article}

\usepackage[arxiv]{cvpr}
\usepackage{microtype}
\usepackage{mathtools}
\usepackage{array}
\usepackage{colortbl}  
\usepackage{placeins}

\newcommand{\method}{SDForcer\xspace}

\newcommand{\ov}{\mathrm{OV}}
\newcommand{\sg}{\operatorname{sg}}

\newcommand{\R}{\mathbb{R}}

\definecolor{cvprblue}{rgb}{0.21,0.49,0.74}
\usepackage[pagebackref,breaklinks,colorlinks,allcolors=cvprblue]{hyperref}

\def\confName{CVPR}
\def\confYear{2027}

\title{SDForcer: Cell-Local Surface-Distance Forcing for O-Voxel Shape Autoencoding}

\author{Shengming Cao, Jiaming Zhang, Zhenkai Wang, Yuchi Ma, Xinglin Hou}

\begin{document}
\twocolumn[{%
\renewcommand\twocolumn[1][]{#1}%
\maketitle
\vspace{-13.5mm}
\begin{center}
    \centering
    \captionsetup{hypcap=false}
    \includegraphics[width=\textwidth]{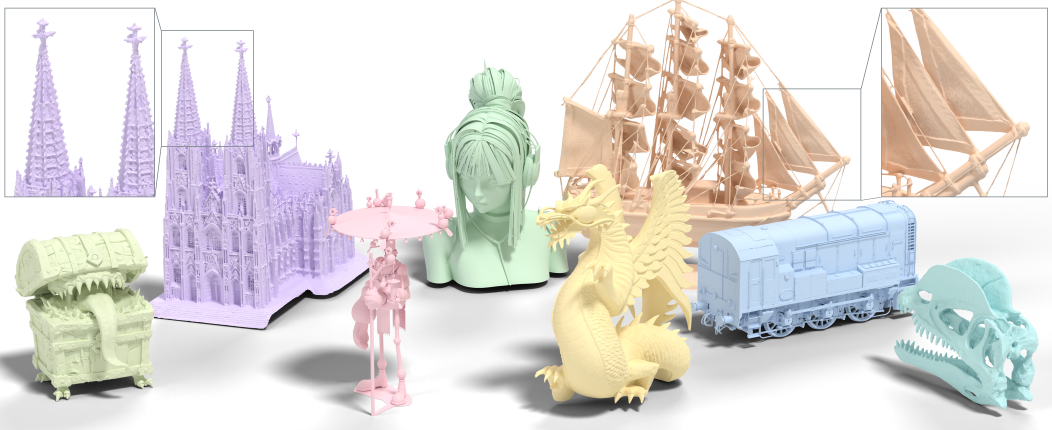}
    \vspace{-4.5mm}
    \captionof{figure}{\textbf{Qualitative reconstruction results of \method.}}
    \label{fig:gallery}
\end{center}
\vspace{-2.5mm}
}]

\begin{abstract}
The reconstruction fidelity of a shape variational autoencoder bounds the geometry available to a downstream 3D generator. Mesh decoders are either field-based, extracting the surface from a scalar field, or field-free, like O-Voxel in TRELLIS.2, which predicts each active cell's mesh attributes directly as a strong practical baseline. Yet nothing in a field-free decoder locates the surface relative to the cell's corners, edges, and dual vertex. Without this local geometric context, direct attribute and rendering losses leave sub-voxel vertex placement under-constrained, especially on occluded interior surfaces, and lack local cues to reject false-positive borderline voxels. We present \method, which introduces corner query features into the O-Voxel decoder via a shared coordinate-conditioned operator on each active cell feature to predict the dual vertex and quad-splitting weight. During training, a linear readout on this operator forms an auxiliary cell-local distance field constrained at the eight corners by unsigned distance magnitudes, which also enter the encoder. Edge-zero and dual-point objectives add targeted supervision at surface crossings and dual vertices. Because these query features remain on the inference path without contouring the field, \method\ improves geometric reconstruction while keeping mesh extraction field-free for open, non-manifold, and thin shapes. On Toys4k-PBR at resolution 512, under the same training budget and 32-channel latent width as fine-tuned TRELLIS.2, \method\ lowers all-surface mesh distance by 4.4\% (lower on 96\% of shapes) and matches or exceeds it on all six metrics with a calibrated decoding threshold. Gains hold on a harder Sketchfab test set and transfer without retraining from resolution 512 to 1024, lowering mesh distance on both sets by 4.9\% and 2.1\% over the fine-tuned baseline (8.4\% and 14.4\% over official TRELLIS.2). Expanding the latent from 32 to 64 channels widens the margin to 6.4\% and makes \method\ best on every metric, showing that the added distance information benefits from higher latent capacity. We find that, without sign supervision, the field learns to change sign across most edges the surface crosses, reflecting an intrinsic link between the learned field and the surface. Image-to-3D experiments confirm that these gains carry over to generation. Weights and models are released at \url{https://voxoul.github.io/projects/sdforcer/}.
\end{abstract}
\vspace{-4mm}

\section{Introduction}
\label{sec:intro}
\vspace{-1.5mm}

Modern 3D generation systems commonly separate geometry compression from latent generation. A shape variational autoencoder (VAE)~\cite{vae} first maps a high-resolution object to a compact latent, after which a diffusion or flow model~\cite{ldm,flowmatching} learns the latent distribution. Because geometry lost during reconstruction cannot be restored downstream, the autoencoder forms a geometric bottleneck. Recent methods focus on structured sparse latents and geometry decoders~\cite{trellis,trellis2,direct3ds2,sparc3d,sparseflex,topomesh}.

\begin{figure}[t]
    \centering
    \includegraphics[width=\columnwidth]{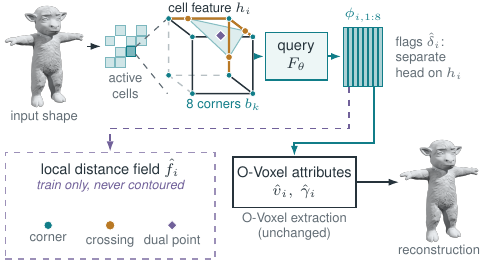}
    \vspace{-5.5mm}
    \caption{\textbf{\method\ in one active cell.} Corner query features $\phi_{i,1:8}$ derived from the cell feature $h_i$ predict the vertex and split weight (solid), while their scalar readout forms a local distance field supervised only during training (dashed).}
    \label{fig:overview}
    \vspace{-6.5mm}
\end{figure}

TRELLIS.2 decodes O-Voxels, a representation close to the final mesh in which each active cell predicts a dual vertex, three edge-intersection flags, and a positive quad-splitting weight for a dual-grid routine~\cite{dualcontouring,trellis2} without a global scalar field. Training supervises them directly and via rendering, yet the decoder lacks an explicit model of how the surface passes through each cell relative to corners, edge crossings, and the dual vertex. Without this cell-level spatial reference, rendering sees only camera-visible outer faces while direct losses regress each vertex in isolation from nearby corners and crossings. Sub-voxel vertex placement thus stays under-constrained on occluded or internal geometry, leaving weak local cues to filter out false-positive borderline voxels when recovering fine surface details.

We supply this missing spatial reference with \method\ (\emph{surface-distance forcing}) in Fig.~\ref{fig:overview}, attaching an anchor-based local distance field per active cell without altering O-Voxel extraction. Because global inside/outside signs from flood fill or winding numbers often fail on open, thin, or self-intersecting meshes, \method\ passes unsigned corner distances to the encoder with native attributes and leaves the local field free in sign. In the decoder, a shared coordinate-conditioned operator evaluates each cell feature at local coordinates, including the eight corners, to produce query features mapped by a linear readout to the scalar field. Supervised only at geometric anchors, corner magnitudes set the scale, direct queries enforce zero field at edge crossings, and trilinearly interpolated corner values keep the field near zero at the ground-truth dual point while pulling the predicted vertex toward that field level. Through these anchor targets, the eight corner query features encode how the surface passes through the cell. Never contoured or used in mesh assembly, these trained query features remain on the inference path to predict the continuous dual vertex and quad-splitting weight, while discrete edge flags keep a separate head on the cell feature and the unchanged O-Voxel converter builds the mesh. \method\ thus brings continuous sub-voxel geometry into O-Voxel decoding without global signs.

Prior work establishes local coordinate-conditioned functions and code grids~\cite{convonet,ifnet,deepls,localimplicitgrid,ldif}, learned cell geometry~\cite{dmc,nmc,ndc}, and differentiable field--surface coupling~\cite{dmtet,flexicubes,sdc,meshsdf,deepmesh}. We test whether auxiliary distance-field features improve an O-Voxel decoder when directly predicting its dual vertex and split weight even though the field never defines the mesh, isolating feature linkage from the auxiliary loss at equal budget and latent width.

Our main contributions are:
\begin{itemize}[leftmargin=*,nosep,topsep=1pt]
    \item To our knowledge, \method\ is among the first shape VAEs to pair a field prior with a field-free mesh output. Unsigned corner distances enter the encoder, while an anchor-based local distance field describes the surface inside each decoded cell and extraction stays field-free.
    \item We design a shared query module predicting the local field alongside the continuous dual vertex and split weight from the same corner query features. Modeling both in one feature space preserves O-Voxel's support for open, non-manifold, and thin geometry.
    \item We show that the learned field changes sign across most surface crossings without sign labels, and that its benefit grows with latent capacity. At equal budget and latent width, \method\ lowers Toys4k-PBR all-surface mesh distance by 4.4\%, holding on Picked-71 and at resolution 1024, while 64 latent channels widen the margin to 6.4\%.
\end{itemize}

\vspace{-2.5mm}
\section{Related Work}
\label{sec:related}
\vspace{-2mm}

\begin{table*}[t]
\centering
\footnotesize
\setlength{\tabcolsep}{5pt}
\renewcommand{\arraystretch}{1.00}
\caption{\textbf{Positioning} by the role of the local geometric signal.}
\vspace{-3.5mm}
\label{tab:positioning}
\begin{tabular}{@{}>{\raggedright\arraybackslash}p{0.38\textwidth}>{\raggedright\arraybackslash}p{0.27\textwidth}>{\raggedright\arraybackslash}p{0.27\textwidth}@{}}
\toprule
Family & Role of local/field signal & What defines the final mesh \\
\midrule
Local implicit representations~\cite{convonet,deepls,localimplicitgrid,ldif,nsvf,octfield,dualocnn} & Local functions / codes & Field evaluation or rendering \\
Learned cell geometry~\cite{dmc,nmc,ndc,topomesh,trellis2,faithc} & Direct cell parameters & Native topology and vertices \\
Implicit--explicit coupling~\cite{dmtet,flexicubes,meshsdf,deepmesh,sdc,odc,dcsdf} & Field coupled to extraction & Field-dependent or dual-contouring mesh \\
\midrule
\textbf{\method\ with O-Voxel} & Auxiliary single-cell distance field whose query features predict geometry & O-Voxel vertex, flags, and split weight \\
\bottomrule
\end{tabular}
\vspace{-6.5mm}
\end{table*}

\paragraph{O-Voxel and mesh-native shape decoders.}
Mesh-native decoders predict cell geometry directly rather than contouring a sampled field~\cite{marchingcubes,dualcontouring}. Deep Marching Cubes optimizes occupancy and edge displacements under a surface loss~\cite{dmc}, Neural Marching Cubes~\cite{nmc} outputs per-cube topology and vertices, and Neural Dual Contouring~\cite{ndc} predicts edge crossings and dual vertices. TopoMesh remeshes targets into a watertight Dual Marching Cubes layout with shared topology, splitting each FlexiCubes corner SDF into an occupancy sign for topology and a magnitude for geometry~\cite{topomesh}. \method\ also separates topology and geometry, yet from the other side. TopoMesh stays field-based on watertight targets, whereas \method\ keeps field-free O-Voxels for non-watertight shapes and uses a local field solely to shape continuous geometry. TRELLIS.2 stores a dual vertex, three intersection flags, and a positive quad-splitting weight per active O-Voxel~\cite{trellis2}, while Faithful Contouring encodes arbitrary meshes without iso-surfacing~\cite{faithc} and AnySurf trains an edge-direction adapter beside the frozen VAE while fine-tuning TRELLIS.2's generators and decoder~\cite{anysurf}. \method\ adds no output attributes or contouring step. It changes only how the dual vertex and split weight are predicted while fine-tuning the whole VAE.

\vspace{-2.5mm}
\paragraph{Local implicit representations.}
Occupancy Networks and DeepSDF represent a whole shape in one coordinate-conditioned function~\cite{occnet,deepsdf}. Later works localize decoding onto grids and octrees, as Convolutional Occupancy Networks interpolate planar or volumetric features~\cite{convonet} while IF-Net samples aligned multi-scale grids~\cite{ifnet} and DeepLS, Local Implicit Grids, and LDIF distribute local functions or codes~\cite{deepls,localimplicitgrid,ldif}. NSVF trilinearly aggregates eight voxel-corner embeddings~\cite{nsvf}, OctField~\cite{octfield} and DualOCNN~\cite{dualocnn} map surface-adaptive octree features to continuous fields, and UltraShape 1.0 applies voxel-conditioned diffusion to structured queries~\cite{ultrashape}. \method\ adapts this coordinate-conditioned trilinear querying as an internal scaffold whose hidden features also predict O-Voxel attributes rather than serving as the final output.

\vspace{-2.5mm}
\paragraph{Implicit \& explicit geometry coupling.}
DefTet jointly optimizes tetrahedral occupancy and vertex deformation~\cite{deftet}, while DMTet couples a discretized field and deformable tetrahedra with differentiable Marching Tetrahedra~\cite{dmtet}. FlexiCubes adds interpolation, splitting, and deformation weights to grid fields~\cite{flexicubes}, extended to sparse grids by SparseFlex~\cite{sparseflex}, while MeshSDF and DeepMesh backpropagate surface losses through implicit fields~\cite{meshsdf,deepmesh}. Occupancy-Based Dual Contouring extracts meshes from occupancy~\cite{odc}, Dual Contouring of Signed Distance Data iteratively solves local quadratic SDF energies without gradients or training~\cite{dcsdf}, and Self-Supervised Dual Contouring enforces field--mesh consistency~\cite{sdc}. Whereas those fields define or drive the mesh, \method's field values decide neither connectivity nor vertex placement, as field-trained features feed only the vertex and split head while discrete flags keep a separate head.

\vspace{-2.5mm}
\paragraph{Sparse shape autoencoding and generation.}
Vector-set latents~\cite{3dshape2vecset,clay,hunyuan3d2,triposg} decode unpositioned tokens via cross-attention into occupancy~\cite{3dshape2vecset,clay} or truncated SDFs~\cite{hunyuan3d2,triposg} for Marching Cubes~\cite{marchingcubes}. Sparse volumetric hierarchies instead reach high resolution without dense evaluation. XCube builds hierarchical sparse grids~\cite{xcube}, TRELLIS and TRELLIS.2 learn structured sparse latents~\cite{trellis,trellis2}, and LoG3D partitions ultra-high-resolution UDF volumes into sparse-VAE blocks~\cite{log3d}. SuperSDF super-resolves narrow-band SDFs~\cite{supersdf}, and Dora adds sharp-edge-aware sampling with a complexity benchmark~\cite{dora}. \method\ keeps TRELLIS.2's sparse hierarchy, acting only on the geometry decoded within each active O-Voxel cell.

Table~\ref{tab:positioning} compares these families against \method\ before Sec.~\ref{sec:method} details our formulation.

\section{Method}
\label{sec:method}

\subsection{Overview}

O-Voxel~\cite{trellis2} describes a mesh by a sparse set of active cells $\mathcal C$. Each cell $i$ stores a dual vertex $v_i$, intersection flags $\delta_i$ for three anchor edges meeting at one corner, and a positive quad-splitting weight $\gamma_i$, from which a fixed converter $\mathcal D_{\ov}$ assembles the mesh. The TRELLIS.2 VAE decodes a feature $h_i$ at each active cell and predicts these attributes from $h_i$ with direct linear heads.

As shown in Fig.~\ref{fig:overview}, \method\ adds a local distance field to each active cell. Given the cell feature $h_i$ and a local coordinate $u\in[0,1]^3$, a query operator $F_\theta$ maps $(h_i, u)$ to a query feature, and a linear readout gives the field value:
\begin{equation}
\phi_i(u)=F_\theta(h_i,u),\qquad \hat f_i(u)=w^\top\phi_i(u)+w_0.
\label{eq:field}
\end{equation}
Unlike a full implicit field, $\hat f_i$ is supervised only at a small set of geometric anchors. Eight corner distances set the cell-wide scale, while surface constraints require the field to vanish at known edge crossings and, through interpolated corner values, at the dual point. Outside these anchors, the field receives no supervision. Meanwhile, the corner query features predict the dual vertex and split weight. The field value itself never enters the mesh, leaving O-Voxel extraction unchanged. Below, Sec.~\ref{sec:ovoxel_instantiation} specifies the input and query operator, Sec.~\ref{sec:linked} connects the corner features to O-Voxel decoding, and Sec.~\ref{sec:local_objectives} defines the anchor objectives.

\subsection{Local Distance Field}
\label{sec:ovoxel_instantiation}

\paragraph{Input.}
We build on the sparse O-Voxel VAE of TRELLIS.2 at resolution $R=512$. For each active cell, the training data provide the target vertex $v_i\in[0,1]^3$, the target flags $\delta_i\in\{0,1\}^3$, and eight corner distances $s_i\in\R^8$ arranged in Marching-Cubes (MC) order. Each entry records the Euclidean distance to the mesh, divided by $4/R$ and clipped to $[-1,1]$. Because the signs stored during preprocessing are unreliable, as examined in Sec.~\ref{sec:sign}, we discard them and feed only the unsigned distance (UDF) magnitudes $|s_i|$ to the sparse VAE encoder:
\begin{equation}
x_i=[v_i,\;\delta_i,\;|s_i|]\in\R^{14}.
\label{eq:input}
\end{equation}
A sparse encoder compresses $x_i$ into a 32-channel latent per active token, and the decoder outputs a 64-channel feature for each active cell, layer-normalized to $h_i\in\R^{64}$.

\paragraph{Query operator.}
{\setlength{\abovedisplayskip}{4pt}\setlength{\belowdisplayskip}{4pt}\setlength{\jot}{1pt}%
Let $b_k\in\{0,1\}^3$, $k=1,\ldots,8$, be the cell corners in MC order, with trilinear weights
\begin{equation}
w_k(u)=\prod_{d\in\{x,y,z\}}\left[b_{kd}u_d+(1-b_{kd})(1-u_d)\right].
\label{eq:basis}
\end{equation}
To evaluate a query point $u$, a linear layer first expands $h_i$ into eight corner embeddings $c_{ik}\in\R^{64}$, which are interpolated at $u$ as $E_i(u)=\sum_k w_k(u)c_{ik}$. In parallel, we encode the centered coordinate $u-\tfrac12$ with six sinusoidal frequencies $2^j\pi$ ($j=0,\ldots,5$)~\cite{nerf}, forming a 36-dimensional embedding mapped by a linear Leaky-ReLU layer to $p(u)\in\R^{64}$. A two-layer SiLU MLP ($128\to128\to64$ channels) then processes $[E_i(u),p(u)]$ to produce the query feature $\phi_i(u)\in\R^{64}$. Because all weights are shared across cells and queries, each cell conditions the operator solely through its feature $h_i$.

We write $\phi_{ik}=\phi_i(b_k)$ for corner query features, $\hat s_{ik}=\hat f_i(b_k)$ for corner field values, and $T(z_i,u)=\sum_k w_k(u)z_{ik}$ for trilinear interpolation of corner scalars $z_i$. With no sign labels supervising the field, its sign remains free.

\vspace{-2.5mm}
\subsection{Linked Decoding}
\label{sec:linked}
\vspace{-1mm}

We concatenate the eight corner query features into
\begin{equation}
r_i=[\phi_{i1},\ldots,\phi_{i8}]\in\R^{512},
\label{eq:link}
\end{equation}
and add to $r_i$ a small context residual produced by a sparse $3^3$ convolution of the decoder features, as specified in Supp.~\ref{sec:supp_schedule}. A linear head maps this combined vector to vertex logits $a_i\in\R^3$ and a split logit $q_i$:
\begin{equation}
\hat v_i=2\sigma(a_i)-\tfrac12,\qquad \hat\gamma_i=\mathrm{softplus}(q_i).
\label{eq:nativeheads}
\end{equation}
As in O-Voxel, $\hat v_i$ may lie up to half a cell outside its cell. Because the intersection flags $\hat\delta_i$ make discrete topology decisions and the local field carries no reliable global sign, we link only the continuous attributes. A separate linear head on $h_i$, thresholded at zero, predicts $\hat\delta_i$ independently. At inference, the unchanged converter builds the mesh
\begin{equation}
\hat M=\mathcal D_{\ov}\!\left(\{(\hat v_i,\hat\delta_i,\hat\gamma_i)\}_{i\in\mathcal C}\right).
\label{eq:ovextract}
\end{equation}
Neither the corner values nor the zero set of $\hat f_i$ enters Eq.~\eqref{eq:ovextract}. Instead, the field shapes the corner query features through its supervision, and because those features remain on the inference path, the learned geometric prior directly guides mesh prediction at test time.

\vspace{-2.5mm}
\subsection{Local Geometric Objectives}
\label{sec:local_objectives}
\vspace{-1mm}

\begin{figure}[t]
    \centering
    \includegraphics[width=\columnwidth]{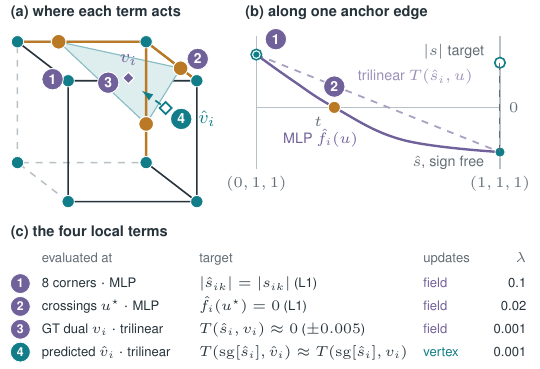}
    \vspace{-4mm}
    \caption{\textbf{The four local terms in one cell.} (a) Corner magnitudes (1) and edge crossings (2) query the MLP directly, whereas the dual-point terms (3, 4) evaluate the trilinear interpolation of the corner values. (b) Profile along one anchor edge. (c) Terms 1--3 update the query operator and its shared features (field), whereas term 4 detaches $\hat s_i$ and updates only the linked vertex head (vertex). The field is never contoured, and values are illustrative.}
    \label{fig:losses}
    \vspace{-3mm}
\end{figure}

Figure~\ref{fig:losses} illustrates the four local terms that supervise the field. Using Smooth-L1 $\rho_\beta$ and the margin penalty $B(x)=\rho_{0.01}(\max(|x|-0.005,0))$, the four losses are
\begin{align}
\mathcal L_{\mathrm{mag}}&=\operatorname{mean}_{i,k}\bigl||\hat s_{ik}|-|s_{ik}|\bigr|,
\label{eq:mag}\\
\mathcal L_{\mathrm{edge}}&=\operatorname{mean}_{(i,e)\in\mathcal V_E}\bigl|\hat f_i(u^\star_{ie})\bigr|,
\label{eq:edge}\\
\mathcal L_{\mathrm{gt}}&=\operatorname{mean}_{i\in\mathcal V_G}B\bigl(T(\hat s_i,\sg[v_i])\bigr),
\label{eq:dualgt}\\
\mathcal L_{\mathrm{pred}}&=\operatorname{mean}_{i\in\mathcal V_P}B\bigl(T(\sg[\hat s_i],\hat v_i)\nonumber\\
&\qquad\qquad\quad-T(\sg[\hat s_i],v_i)\bigr).
\label{eq:dual}
\end{align}%
}%
Here, $\mathcal L_{\mathrm{mag}}$ matches only the corner magnitudes so that the sign remains free. Meanwhile, $\mathcal L_{\mathrm{edge}}$ drives the field to zero at the known crossing $u^\star_{ie}$ on each crossed anchor edge $e$, and $\mathcal L_{\mathrm{gt}}$ keeps the interpolated corner values near zero at the ground-truth dual point. For the predicted vertex, a fixed target is unreliable because the learned field is not exactly zero at the ground-truth vertex. Pulling $\hat v_i$ to the zero level would misplace it, while a wider tolerance band would be too loose. Instead, $\mathcal L_{\mathrm{pred}}$ detaches the field ($\sg$, stop-gradient) and pulls $\hat v_i$ toward the field value at the ground-truth vertex, relying only on relative field values. We define the binary masks $\mathcal V_E,\mathcal V_G,\mathcal V_P$ in Supp.~\ref{sec:supp_masks} to select valid anchor crossings and dual points inside the cell.

\subsection{Training Objective}
\label{sec:gradient_semantics}

Following TRELLIS.2~\cite{trellis2}, the base objective is
{\setlength{\abovedisplayskip}{6.5pt}\setlength{\belowdisplayskip}{6.5pt}%
\begin{align}
\mathcal L_{\mathrm{base}}={}&\lambda_{\mathrm{sub}}\!\sum_l\mathcal L_{\mathrm{sub}}^{(l)}+\lambda_{\mathrm{int}}\mathcal L_{\mathrm{int}}+\lambda_{\mathrm{vert}}\mathcal L_{\mathrm{vert}}+\mathcal L_{\mathrm{mask}}\nonumber\\
&+\lambda_{\mathrm{depth}}\mathcal L_{\mathrm{depth}}+\mathcal L_{\mathrm{normal}}+\lambda_{\mathrm{KL}}\mathcal L_{\mathrm{KL}},
\label{eq:base}
\end{align}
where $\mathcal L_{\mathrm{sub}}^{(l)}$ is the BCE/focal~\cite{focal} subdivision loss of level $l$, $\mathcal L_{\mathrm{int}}$ is BCE on the flags, $\mathcal L_{\mathrm{vert}}$ is vertex MSE, $\mathcal L_{\mathrm{mask}}$ and $\mathcal L_{\mathrm{depth}}$ compare rendered masks and depths, and $\mathcal L_{\mathrm{normal}}$ combines L1, SSIM~\cite{ssim}, and LPIPS~\cite{lpips} losses on rendered normals. The split weight $\hat\gamma_i$ is supervised only through rendering. Adding the four local terms gives the full objective
\begin{align}
\mathcal L={}&\mathcal L_{\mathrm{base}}+\lambda_{\mathrm{mag}}\mathcal L_{\mathrm{mag}}+\lambda_{\mathrm{edge}}\mathcal L_{\mathrm{edge}}\nonumber\\
&+\lambda_{\mathrm{gt}}\mathcal L_{\mathrm{gt}}+\lambda_{\mathrm{pred}}\mathcal L_{\mathrm{pred}},
\label{eq:total}
\end{align}%
}%
with all weights listed in Supp.~\ref{sec:supp_schedule}.

\begin{table*}[t]
\centering
\scriptsize
\setlength{\tabcolsep}{2.7pt}
\setlength{\aboverulesep}{0.22ex}
\setlength{\belowrulesep}{0.38ex}
\renewcommand{\arraystretch}{0.95}
\caption{\textbf{Shape reconstruction under standard decoding.} All methods are scored by our evaluator, with MD and CD scaled by $10^{6}$ and cells shaded from green (better) to red (worse). Within each resolution, the best result is in bold and the second best is underlined. \S~Evaluated on 469 of 473 shapes (four lack sharp edges).}
\vspace{-2mm}
\label{tab:main}
\begin{tabular}{@{}l c cccccc c cccccc@{}}
\toprule
 & & \multicolumn{6}{c}{Toys4k-PBR} & & \multicolumn{6}{c}{Picked-71} \\
\cmidrule(lr){3-8}\cmidrule(l){10-15}
 & & \multicolumn{2}{c}{All surface} & \multicolumn{2}{c}{Outer surface} & \multicolumn{2}{c}{Normal} & &
   \multicolumn{2}{c}{All surface} & \multicolumn{2}{c}{Outer surface} & \multicolumn{2}{c}{Normal} \\
\cmidrule(lr){3-4}\cmidrule(lr){5-6}\cmidrule(lr){7-8}\cmidrule(lr){10-11}\cmidrule(lr){12-13}\cmidrule(l){14-15}
Method & Res. & MD$\downarrow$ & F1$_{10^{-8}}\!\uparrow$ & CD$\downarrow$ & F1$_{10^{-6}}\!\uparrow$ & PSNR$\uparrow$ & LPIPS$\downarrow$ & &
         MD$\downarrow$ & F1$_{10^{-8}}\!\uparrow$ & CD$\downarrow$ & F1$_{10^{-6}}\!\uparrow$ & PSNR$\uparrow$ & LPIPS$\downarrow$ \\
\midrule
TRELLIS~\cite{trellis} & 256 & \cellcolor[rgb]{1.00,0.91,0.76}46.22 & \cellcolor[rgb]{1.00,0.90,0.76}0.0779 & \cellcolor[rgb]{1.00,0.91,0.76}2.461 & \cellcolor[rgb]{1.00,0.92,0.76}0.6079 & \cellcolor[rgb]{0.99,0.89,0.77}26.540 & \cellcolor[rgb]{1.00,0.90,0.76}0.0542 &  & \cellcolor[rgb]{1.00,0.91,0.76}77.22 & \cellcolor[rgb]{1.00,0.91,0.76}0.0460 & \cellcolor[rgb]{1.00,0.92,0.76}5.067 & \cellcolor[rgb]{0.99,0.89,0.77}0.4230 & \cellcolor[rgb]{0.99,0.86,0.78}20.622 & \cellcolor[rgb]{0.99,0.87,0.78}0.0865 \\
\midrule
Dora~\cite{dora} (2K tokens)$^\S$ & 512 & \cellcolor[rgb]{0.99,0.86,0.78}81.86 & \cellcolor[rgb]{0.99,0.80,0.80}0.0224 & \cellcolor[rgb]{0.99,0.86,0.78}26.23 & \cellcolor[rgb]{0.99,0.80,0.80}0.2125 & \cellcolor[rgb]{0.99,0.80,0.80}21.639 & \cellcolor[rgb]{0.99,0.80,0.80}0.0901 &  & \cellcolor[rgb]{0.99,0.86,0.78}152.4 & \cellcolor[rgb]{0.99,0.83,0.79}0.0268 & \cellcolor[rgb]{0.99,0.80,0.80}81.25 & \cellcolor[rgb]{0.99,0.80,0.80}0.2096 & \cellcolor[rgb]{0.99,0.80,0.80}18.538 & \cellcolor[rgb]{0.99,0.80,0.80}0.1168 \\
Dora~\cite{dora} (4K tokens)$^\S$ & 512 & \cellcolor[rgb]{0.99,0.89,0.77}81.78 & \cellcolor[rgb]{0.99,0.80,0.80}0.0224 & \cellcolor[rgb]{0.99,0.89,0.77}26.19 & \cellcolor[rgb]{0.99,0.83,0.79}0.2129 & \cellcolor[rgb]{0.99,0.83,0.79}21.652 & \cellcolor[rgb]{0.99,0.83,0.79}0.0863 &  & \cellcolor[rgb]{0.99,0.89,0.77}152.3 & \cellcolor[rgb]{0.99,0.86,0.78}0.0270 & \cellcolor[rgb]{0.99,0.83,0.79}81.22 & \cellcolor[rgb]{0.99,0.83,0.79}0.2106 & \cellcolor[rgb]{0.99,0.83,0.79}18.565 & \cellcolor[rgb]{0.99,0.83,0.79}0.1122 \\
Direct3D-S2~\cite{direct3ds2} & 512 & \cellcolor[rgb]{0.99,0.80,0.80}162.4 & \cellcolor[rgb]{0.99,0.83,0.79}0.0268 & \cellcolor[rgb]{0.99,0.80,0.80}27.99 & \cellcolor[rgb]{0.99,0.86,0.78}0.3093 & \cellcolor[rgb]{0.99,0.86,0.78}25.332 & \cellcolor[rgb]{0.99,0.87,0.78}0.0768 &  & \cellcolor[rgb]{0.99,0.80,0.80}159.8 & \cellcolor[rgb]{0.99,0.80,0.80}0.0243 & \cellcolor[rgb]{0.99,0.86,0.78}73.30 & \cellcolor[rgb]{0.99,0.86,0.78}0.2665 & \cellcolor[rgb]{0.99,0.89,0.77}21.466 & \cellcolor[rgb]{0.99,0.87,0.78}0.0865 \\
TripoSF~\cite{sparseflex} & 512 & \cellcolor[rgb]{1.00,0.94,0.75}1.268 & \cellcolor[rgb]{1.00,0.94,0.75}0.7349 & \cellcolor[rgb]{1.00,0.94,0.75}0.5432 & \cellcolor[rgb]{1.00,0.95,0.75}0.9151 & \cellcolor[rgb]{1.00,0.94,0.75}36.622 & \cellcolor[rgb]{0.96,0.97,0.75}\underline{0.0123} &  & \cellcolor[rgb]{1.00,0.94,0.75}1.615 & \cellcolor[rgb]{1.00,0.94,0.75}0.5108 & \cellcolor[rgb]{1.00,0.95,0.75}0.9861 & \cellcolor[rgb]{1.00,0.94,0.75}0.8959 & \cellcolor[rgb]{1.00,0.94,0.75}28.183 & \cellcolor[rgb]{1.00,0.97,0.74}0.0318 \\
TRELLIS.2~\cite{trellis2} & 512 & \cellcolor[rgb]{0.97,0.97,0.75}0.0321 & \cellcolor[rgb]{0.96,0.97,0.75}0.8875 & \cellcolor[rgb]{0.97,0.97,0.75}0.4130 & \cellcolor[rgb]{0.95,0.96,0.75}0.9269 & \cellcolor[rgb]{1.00,0.97,0.74}39.114 & \cellcolor[rgb]{1.00,0.97,0.74}0.0178 &  & \cellcolor[rgb]{0.97,0.97,0.75}0.1905 & \cellcolor[rgb]{1.00,0.97,0.74}0.5254 & \cellcolor[rgb]{0.95,0.96,0.75}\underline{0.5320} & \cellcolor[rgb]{1.00,0.97,0.74}0.8962 & \cellcolor[rgb]{1.00,0.97,0.74}29.291 & \cellcolor[rgb]{1.00,0.94,0.75}0.0320 \\
TRELLIS.2-FT & 512 & \cellcolor[rgb]{0.93,0.96,0.75}\underline{0.0296} & \cellcolor[rgb]{0.92,0.96,0.76}\underline{0.8899} & \cellcolor[rgb]{0.93,0.96,0.75}\underline{0.3677} & \cellcolor[rgb]{0.91,0.96,0.76}\underline{0.9277} & \cellcolor[rgb]{0.90,0.96,0.76}\textbf{41.264} & \cellcolor[rgb]{0.88,0.96,0.76}\textbf{0.0086} &  & \cellcolor[rgb]{0.93,0.96,0.75}\underline{0.1647} & \cellcolor[rgb]{0.97,0.97,0.75}\underline{0.5277} & \cellcolor[rgb]{0.91,0.96,0.76}\textbf{0.4880} & \cellcolor[rgb]{0.97,0.97,0.75}\underline{0.9000} & \cellcolor[rgb]{0.97,0.97,0.75}\underline{29.918} & \cellcolor[rgb]{0.96,0.97,0.75}\underline{0.0275} \\
\method & 512 & \cellcolor[rgb]{0.90,0.96,0.76}\textbf{0.0283} & \cellcolor[rgb]{0.88,0.96,0.76}\textbf{0.8931} & \cellcolor[rgb]{0.90,0.96,0.76}\textbf{0.3673} & \cellcolor[rgb]{0.87,0.96,0.77}\textbf{0.9278} & \cellcolor[rgb]{0.93,0.96,0.75}\underline{41.261} & \cellcolor[rgb]{0.88,0.96,0.76}\textbf{0.0086} &  & \cellcolor[rgb]{0.90,0.96,0.76}\textbf{0.1622} & \cellcolor[rgb]{0.93,0.96,0.75}\textbf{0.5348} & \cellcolor[rgb]{0.91,0.96,0.76}\textbf{0.4880} & \cellcolor[rgb]{0.93,0.96,0.75}\textbf{0.9005} & \cellcolor[rgb]{0.93,0.96,0.75}\textbf{29.959} & \cellcolor[rgb]{0.92,0.96,0.76}\textbf{0.0273} \\
\midrule
Direct3D-S2~\cite{direct3ds2} & 1024 & \cellcolor[rgb]{0.99,0.83,0.79}158.6 & \cellcolor[rgb]{0.99,0.87,0.78}0.0419 & \cellcolor[rgb]{0.99,0.83,0.79}26.56 & \cellcolor[rgb]{1.00,0.89,0.77}0.4679 & \cellcolor[rgb]{1.00,0.91,0.76}29.175 & \cellcolor[rgb]{1.00,0.94,0.75}0.0288 &  & \cellcolor[rgb]{0.99,0.83,0.79}159.5 & \cellcolor[rgb]{0.99,0.89,0.77}0.0326 & \cellcolor[rgb]{1.00,0.89,0.77}71.26 & \cellcolor[rgb]{1.00,0.91,0.76}0.4383 & \cellcolor[rgb]{1.00,0.91,0.76}24.622 & \cellcolor[rgb]{1.00,0.90,0.76}0.0369 \\
TripoSF~\cite{sparseflex} & 1024 & \cellcolor[rgb]{1.00,0.97,0.74}0.3089 & \cellcolor[rgb]{1.00,0.97,0.74}0.8655 & \cellcolor[rgb]{1.00,0.97,0.74}0.4388 & \cellcolor[rgb]{0.98,0.97,0.74}0.9218 & \cellcolor[rgb]{0.97,0.97,0.75}40.533 & \cellcolor[rgb]{0.92,0.96,0.76}0.0091 &  & \cellcolor[rgb]{1.00,0.97,0.74}0.5593 & \cellcolor[rgb]{0.90,0.96,0.76}0.7249 & \cellcolor[rgb]{0.98,0.97,0.74}0.7877 & \cellcolor[rgb]{0.90,0.96,0.76}0.9180 & \cellcolor[rgb]{0.90,0.96,0.76}32.883 & \cellcolor[rgb]{0.88,0.96,0.76}0.0173 \\
TRELLIS.2~\cite{trellis2} & 1024 & \cellcolor[rgb]{0.87,0.96,0.77}0.0041 & \cellcolor[rgb]{0.84,0.95,0.77}\underline{0.9704} & \cellcolor[rgb]{0.87,0.96,0.77}0.3552 & \cellcolor[rgb]{0.80,0.95,0.78}\textbf{0.9310} & \cellcolor[rgb]{0.87,0.96,0.77}46.150 & \cellcolor[rgb]{0.84,0.95,0.77}\underline{0.0082} &  & \cellcolor[rgb]{0.87,0.96,0.77}0.0254 & \cellcolor[rgb]{0.87,0.96,0.77}0.7898 & \cellcolor[rgb]{0.87,0.96,0.77}0.3771 & \cellcolor[rgb]{0.87,0.96,0.77}0.9301 & \cellcolor[rgb]{0.87,0.96,0.77}35.889 & \cellcolor[rgb]{0.84,0.95,0.77}\underline{0.0107} \\
TRELLIS.2-FT & 1024 & \cellcolor[rgb]{0.83,0.95,0.77}\underline{0.0040} & \cellcolor[rgb]{0.84,0.95,0.77}\underline{0.9704} & \cellcolor[rgb]{0.80,0.95,0.78}\textbf{0.3296} & \cellcolor[rgb]{0.84,0.95,0.77}\underline{0.9308} & \cellcolor[rgb]{0.83,0.95,0.77}\underline{48.799} & \cellcolor[rgb]{0.80,0.95,0.78}\textbf{0.0024} &  & \cellcolor[rgb]{0.83,0.95,0.77}\underline{0.0222} & \cellcolor[rgb]{0.83,0.95,0.77}\underline{0.7942} & \cellcolor[rgb]{0.84,0.95,0.77}\underline{0.3476} & \cellcolor[rgb]{0.83,0.95,0.77}\underline{0.9319} & \cellcolor[rgb]{0.83,0.95,0.77}\underline{36.676} & \cellcolor[rgb]{0.80,0.95,0.78}\textbf{0.0080} \\
\method & 1024 & \cellcolor[rgb]{0.80,0.95,0.78}\textbf{0.0038} & \cellcolor[rgb]{0.80,0.95,0.78}\textbf{0.9712} & \cellcolor[rgb]{0.83,0.95,0.77}\underline{0.3301} & \cellcolor[rgb]{0.84,0.95,0.77}\underline{0.9308} & \cellcolor[rgb]{0.80,0.95,0.78}\textbf{48.807} & \cellcolor[rgb]{0.80,0.95,0.78}\textbf{0.0024} &  & \cellcolor[rgb]{0.80,0.95,0.78}\textbf{0.0217} & \cellcolor[rgb]{0.80,0.95,0.78}\textbf{0.7981} & \cellcolor[rgb]{0.80,0.95,0.78}\textbf{0.3448} & \cellcolor[rgb]{0.80,0.95,0.78}\textbf{0.9330} & \cellcolor[rgb]{0.80,0.95,0.78}\textbf{36.718} & \cellcolor[rgb]{0.80,0.95,0.78}\textbf{0.0080} \\
\bottomrule
\end{tabular}
\end{table*}

\begin{table*}[t]
\centering
\scriptsize
\setlength{\tabcolsep}{2.7pt}
\setlength{\aboverulesep}{0.20ex}
\setlength{\belowrulesep}{0.35ex}
\renewcommand{\arraystretch}{0.95}
\caption{\textbf{Calibrated decoding.} For each resolution, the better result is shown in bold, and the \emph{vs.\ std.} rows in parentheses report each model's relative gain over its own standard-decoding result in Tab.~\ref{tab:main} (red denotes improvement).}
\vspace{-2mm}
\label{tab:calib}
\begin{tabular}{@{}l c cccccc c cccccc@{}}
\toprule
 & & \multicolumn{6}{c}{Toys4k-PBR} & & \multicolumn{6}{c}{Picked-71} \\
\cmidrule(lr){3-8}\cmidrule(l){10-15}
 & & \multicolumn{2}{c}{All surface} & \multicolumn{2}{c}{Outer surface} & \multicolumn{2}{c}{Normal} & &
   \multicolumn{2}{c}{All surface} & \multicolumn{2}{c}{Outer surface} & \multicolumn{2}{c}{Normal} \\
\cmidrule(lr){3-4}\cmidrule(lr){5-6}\cmidrule(lr){7-8}\cmidrule(lr){10-11}\cmidrule(lr){12-13}\cmidrule(l){14-15}
Method & Res. & MD$\downarrow$ & F1$_{10^{-8}}\!\uparrow$ & CD$\downarrow$ & F1$_{10^{-6}}\!\uparrow$ & PSNR$\uparrow$ & LPIPS$\downarrow$ & &
         MD$\downarrow$ & F1$_{10^{-8}}\!\uparrow$ & CD$\downarrow$ & F1$_{10^{-6}}\!\uparrow$ & PSNR$\uparrow$ & LPIPS$\downarrow$ \\
\midrule
TRELLIS.2-FT & 512 & 0.0284 & 0.8896 & 0.3348 & 0.9280 & 42.821 & \textbf{0.0045} &  & 0.1634 & 0.5258 & 0.4594 & 0.8993 & 30.136 & 0.0243 \\
\quad{\color{gray}\textit{vs.\ std.}} &  & {\color{red}(+4.2\%)} & {\color{gray}(0.0\%)} & {\color{red}(+8.9\%)} & {\color{gray}(0.0\%)} & {\color{red}(+3.8\%)} & {\color{red}(+47.0\%)} &  & {\color{red}(+0.8\%)} & {\color{gray}($-$0.4\%)} & {\color{red}(+5.8\%)} & {\color{gray}($-$0.1\%)} & {\color{red}(+0.7\%)} & {\color{red}(+11.8\%)} \\
\method & 512 & \textbf{0.0271} & \textbf{0.8928} & \textbf{0.3344} & \textbf{0.9281} & \textbf{42.881} & \textbf{0.0045} &  & \textbf{0.1608} & \textbf{0.5330} & \textbf{0.4574} & \textbf{0.8998} & \textbf{30.199} & \textbf{0.0239} \\
\quad{\color{gray}\textit{vs.\ std.}} &  & {\color{red}(+4.3\%)} & {\color{gray}(0.0\%)} & {\color{red}(+9.0\%)} & {\color{gray}(0.0\%)} & {\color{red}(+3.9\%)} & {\color{red}(+48.0\%)} &  & {\color{red}(+0.8\%)} & {\color{gray}($-$0.3\%)} & {\color{red}(+6.3\%)} & {\color{gray}($-$0.1\%)} & {\color{red}(+0.8\%)} & {\color{red}(+12.4\%)} \\
\midrule
TRELLIS.2-FT & 1024 & 0.0036 & 0.9703 & \textbf{0.3158} & \textbf{0.9310} & 50.269 & \textbf{0.0011} &  & 0.0221 & 0.7930 & 0.3305 & 0.9323 & 37.105 & 0.0063 \\
\quad{\color{gray}\textit{vs.\ std.}} &  & {\color{red}(+9.5\%)} & {\color{gray}(0.0\%)} & {\color{red}(+4.2\%)} & {\color{gray}(0.0\%)} & {\color{red}(+3.0\%)} & {\color{red}(+54.6\%)} &  & {\color{red}(+0.2\%)} & {\color{gray}($-$0.1\%)} & {\color{red}(+4.9\%)} & {\color{gray}(0.0\%)} & {\color{red}(+1.2\%)} & {\color{red}(+21.5\%)} \\
\method & 1024 & \textbf{0.0035} & \textbf{0.9711} & 0.3160 & 0.9309 & \textbf{50.330} & \textbf{0.0011} &  & \textbf{0.0216} & \textbf{0.7972} & \textbf{0.3274} & \textbf{0.9334} & \textbf{37.171} & \textbf{0.0061} \\
\quad{\color{gray}\textit{vs.\ std.}} &  & {\color{red}(+8.9\%)} & {\color{gray}(0.0\%)} & {\color{red}(+4.3\%)} & {\color{gray}(0.0\%)} & {\color{red}(+3.1\%)} & {\color{red}(+55.6\%)} &  & {\color{red}(+0.3\%)} & {\color{gray}($-$0.1\%)} & {\color{red}(+5.1\%)} & {\color{gray}(0.0\%)} & {\color{red}(+1.2\%)} & {\color{red}(+23.3\%)} \\
\bottomrule
\end{tabular}
\vspace{-6mm}
\end{table*}

\subsection{Training and Inference}
\label{sec:training}

We fine-tune the encoder and decoder from the official TRELLIS.2 shape VAE together with the distance-input columns, the query operator with its context residual, and the linked head. These added modules remain active at inference, increasing parameters by only about $0.025\%$. Because the query operator evaluates eight corner queries per active cell with a small shared MLP, the extra inference overhead stays modest and scales linearly with the number of active cells. Training follows the TRELLIS.2 configuration with $\lambda_{\mathrm{sub}}$ raised from $0.1$ to $0.2$, and our baseline, TRELLIS.2-FT, is fine-tuned from the same model under identical settings. Under the schedule in Supp.~\ref{sec:supp_schedule}, \method\ trains only the new parameters for the first 50k steps and then fine-tunes all parameters jointly. During training, rendering uses ground-truth flags, whereas inference uses predicted flags.

\vspace{-2.5mm}
\section{Experiments}
\label{sec:experiments}
\vspace{-1.5mm}

\subsection{Reconstruction Protocol}
\label{sec:protocol}
\vspace{-1mm}

We evaluate on two test sets. Toys4k-PBR restricts the Toys4k~\cite{toys4k} test set of TRELLIS.2~\cite{trellis2} to assets with full PBR maps, whereas Picked-71 contains featured Sketchfab assets we assembled, analogous to the Sketchfab Featured set of TRELLIS.2, with selection, licenses, and credits listed in Supp.~\ref{sec:supp_assets}. Following the TRELLIS.2 protocol, we decode shapes at resolutions 512 and 1024, using 32 latent channels per active token except in the 64-channel study of Sec.~\ref{sec:width}. Here, TRELLIS.2 denotes the official released model, TRELLIS.2-FT is the fine-tuned baseline trained with a larger subdivision loss weight, and \method\ is fine-tuned from the same checkpoint under identical settings as described in Sec.~\ref{sec:training}, with both evaluated at 250k steps. For reference, we also score the released shape VAEs of TRELLIS~\cite{trellis}, Dora~\cite{dora}, Direct3D-S2~\cite{direct3ds2}, and TripoSF~\cite{sparseflex} with the same evaluator at their native output resolutions.

Following TRELLIS.2, we report all-surface MD and its F1, outer-surface CD and its F1, and rendered-normal PSNR and LPIPS~\cite{lpips}, using the evaluation setup detailed in Supp.~\ref{sec:supp_eval}. The only change is that CD samples 1.5 million instead of one million points, so our CD values are not directly comparable to published TRELLIS.2 numbers. Squared distances determine the F1 thresholds ($10^{-8}$ and $10^{-6}$), and we include one extra decimal place beyond TRELLIS.2 so differences between fine-tuned models remain visible. We treat a difference as significant when its 95\% paired bootstrap interval~\cite{bootstrap} over shapes excludes zero.

\vspace{-2mm}
\paragraph{Decoding threshold.}
At its final subdivision level, the O-Voxel decoder retains voxels whose subdivision logit exceeds $0$. Lowering this cutoff admits borderline voxels to recover missed surface regions, though it also risks introducing false positives. Because \method\ fits local surface geometry more accurately, we expect it to reject such false positives better and benefit more from a looser setting. Alongside the \emph{standard} threshold of $0$, we therefore evaluate a \emph{calibrated} threshold of $-0.85$ at the finest level, selected once on a disjoint private validation set and kept fixed across all models without changing any weights.

\vspace{-2.5mm}
\subsection{Reconstruction Results}
\vspace{-1mm}

Table~\ref{tab:main} summarizes all methods under standard decoding, and Tab.~\ref{tab:calib} compares the fine-tuned models under calibrated decoding. Across both datasets and resolutions, the O-Voxel decoders achieve far lower mesh distance and higher F1 than the competing VAEs. At resolution 512, fine-tuning alone improves every metric over the official TRELLIS.2 model. On Toys4k-PBR under standard decoding, \method\ reduces all-surface MD by $4.4\%$ relative to TRELLIS.2-FT, lowering error on $96\%$ of shapes, and raises F1, while outer-surface CD and normal rendering stay on par.

In Tab.~\ref{tab:calib}, calibration at 512 substantially improves both models, and \method\ keeps its geometric lead with $4.5\%$ lower MD, again winning on $96\%$ of shapes. It also gains more from the newly retained borderline voxels. Whereas its rendering metrics match TRELLIS.2-FT under standard decoding, they become significantly better after calibration, with higher PSNR and roughly $1\%$ lower LPIPS, a difference smaller than the table's display precision. This confirms our expectation from Sec.~\ref{sec:protocol} that \method\ tolerates the looser threshold without adding false positives. \method\ thus matches or exceeds TRELLIS.2-FT on every metric, with per-shape comparisons in Supp.~Tab.~\ref{tab:winrates} showing F1 gains on $92\%$ of Toys4k-PBR shapes, so its improvement adds to calibration rather than being absorbed by it. On the harder Picked-71 set, evaluated with all settings frozen, \method\ lowers MD by about $1.5\%$ and raises F1 under both decodings, while its normal renderings become significantly better and outer-surface CD stays on par or slightly favors it.

\vspace{-2mm}
\paragraph{Decoding at resolution 1024.}
Although TRELLIS.2-FT and \method\ are trained only at 512, the lower block of Tab.~\ref{tab:main} shows that their weights decode directly at 1024 without retraining. The geometric margin even widens at this higher resolution. Relative to TRELLIS.2-FT, \method\ lowers MD by $4.9\%$ on Toys4k-PBR and $2.1\%$ on Picked-71, up from $4.4\%$ and $1.5\%$ at 512, while cutting MD by $8.4\%$ and $14.4\%$ relative to the official TRELLIS.2 model and achieving the highest all-surface F1 on both sets. On Picked-71, it ranks best or tied on every metric, whereas outer-surface CD and its F1 stay on par on Toys4k-PBR. Calibrated decoding at 1024 in the lower block of Tab.~\ref{tab:calib} shows the same trend, as \method\ lowers MD by $4.2\%$ on Toys4k-PBR and $2.2\%$ on Picked-71, improving $98\%$ and $94\%$ of shapes, respectively, and again leads on every Picked-71 metric.

\begin{figure*}[tb]
    \centering
    \includegraphics[width=\textwidth]{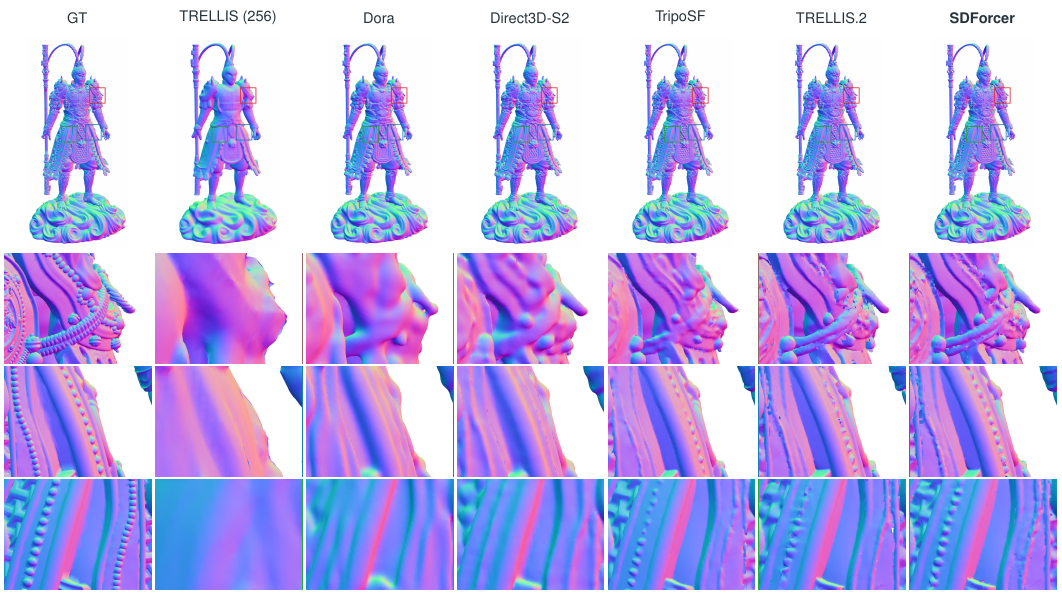}
    \vspace{-4.2mm}
    \caption{\textbf{Reconstruction of a complex character} (6.4M triangles, outside both test sets). Rendered normal maps are shown at the top with close-ups of the boxed regions below, using the 64-channel \method\ model from Sec.~\ref{sec:width}.}
    \label{fig:wukong}
    \vspace{-4.5mm}
\end{figure*}

In the qualitative comparisons of Fig.~\ref{fig:wukong} and Supp.~Figs.~\ref{fig:supp_focus_a}--\ref{fig:supp_focus_b}, the field-based models smooth away surface reliefs and thin structures, while TripoSF breaks thin components apart. By contrast, the O-Voxel models preserve the sharpest geometry and stay closest to the ground truth. Within this family, \method\ reproduces fine details such as the bead chains more cleanly than TRELLIS.2 and yields lower error maps at 1024 in Supp.~Fig.~\ref{fig:compare1024}.

\vspace{-4mm}
\paragraph{Where the gain shows.}
With 32 channels, the largest and most consistent gains appear in all-surface MD and F1. On Picked-71, whose shapes carry richer visible detail, normal renderings also improve under standard decoding, with PSNR higher on $61\%$ of shapes at 512 and $85\%$ at 1024, while outer-surface CD stays on par. Three properties of \method\ are consistent with this behavior, although we do not test them separately. Because the distance objectives act on every active cell, they constrain interior and occluded surfaces that rendering losses and outer-surface metrics never observe. The dual vertex is also decoded from query features whose field is trained under Eqs.~\eqref{eq:edge} and~\eqref{eq:dualgt} to vanish at the surface. The $0.05$-voxel MD-F1 threshold and normal maps on detailed visible shapes resolve this sub-voxel placement, whereas the ten-times coarser outer-surface F1 threshold does not. Finally, the corner distances directly supply the encoder with in-cell surface positions, an input change isolated in Tab.~\ref{tab:ablations}. When the latent is widened to 64 channels in Sec.~\ref{sec:width}, these gains extend to every metric on both test sets, and Supp.~\ref{sec:supp_why} provides the full per-metric breakdown.

\begin{figure*}[t]
\centering
\includegraphics[width=\textwidth]{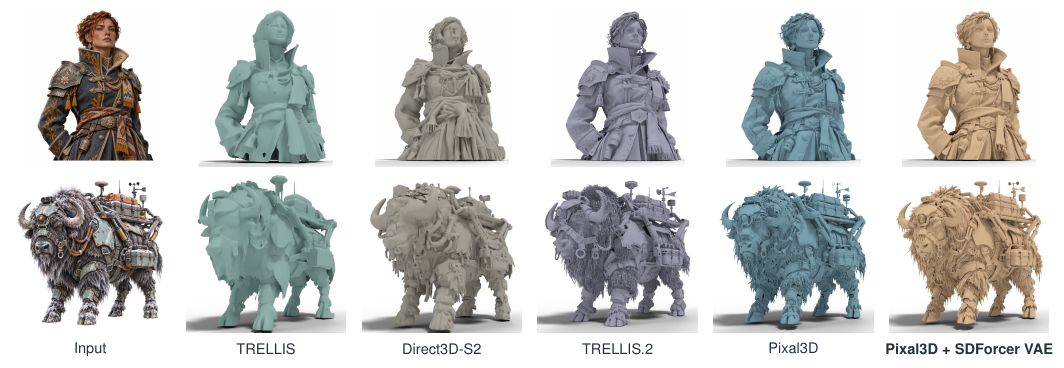}
\vspace{-4.5mm}
\caption{\textbf{Qualitative comparisons of single-view 3D generation.}}
\label{fig:wild_a}
\vspace{-4.5mm}
\end{figure*}

\vspace{-2.5mm}
\subsection{Ablation and Design Analysis}
\label{sec:ablations}

\begin{table}[t]
\centering
\scriptsize
\setlength{\tabcolsep}{2.4pt}
\setlength{\aboverulesep}{0.24ex}
\setlength{\belowrulesep}{0.40ex}
\renewcommand{\arraystretch}{0.95}
\caption{\textbf{Ablations} on Toys4k-PBR at resolution 512 (units follow Tab.~\ref{tab:main}), adding components one at a time.}
\vspace{-3mm}
\label{tab:ablations}
\begin{tabular}{@{}lcccccc@{}}
\toprule
Variant & MD$\downarrow$ & F1$_{10^{-8}}\!\uparrow$ & CD$\downarrow$ & F1$_{10^{-6}}\!\uparrow$ & PSNR$\uparrow$ & LPIPS$\downarrow$ \\
\midrule
\multicolumn{7}{@{}l}{\emph{Standard decoding}} \\
TRELLIS.2-FT               & 0.0296 & 0.8899 & 0.3677 & 0.9277 & 41.264 & \textbf{0.0086} \\
+ distance input only      & 0.0296 & \textbf{0.8949} & 0.3727 & 0.9277 & 41.115 & 0.0095 \\
+ field (aux.\ loss only) & 0.0287 & 0.8922 & \textbf{0.3669} & \textbf{0.9278} & \textbf{41.268} & \textbf{0.0086} \\
+ linkage (\method)        & \textbf{0.0283} & 0.8931 & 0.3673 & \textbf{0.9278} & 41.261 & \textbf{0.0086} \\
\midrule
\multicolumn{7}{@{}l}{\emph{Calibrated decoding}} \\
TRELLIS.2-FT               & 0.0284 & 0.8896 & 0.3348 & 0.9280 & 42.821 & \textbf{0.0045} \\
+ field (aux.\ loss only) & 0.0275 & 0.8919 & \textbf{0.3340} & 0.9280 & 42.877 & \textbf{0.0045} \\
+ linkage (\method)        & \textbf{0.0271} & \textbf{0.8928} & 0.3344 & \textbf{0.9281} & \textbf{42.881} & \textbf{0.0045} \\
\bottomrule
\end{tabular}
\vspace{-7mm}
\end{table}

\paragraph{Input, field, and linkage.}
Relative to TRELLIS.2-FT, \method\ makes three changes. It feeds eight unsigned corner distances to the encoder, supervises a local distance field on the decoded cell features, and uses the field's corner query features to predict the dual vertex and split weight. Table~\ref{tab:ablations} introduces these components one at a time. The input-only variant attains the highest all-surface F1 under standard decoding, but its MD remains at the TRELLIS.2-FT level while its outer-surface CD and rendering metrics degrade, showing that distance input alone does not produce the MD improvement. Adding the auxiliary field and its losses while predicting all native attributes with direct heads already lowers MD and raises F1 over TRELLIS.2-FT, so the field benefits the decoder even when used only as a training loss. Linking the corner query features to the vertex and split head delivers a further all-surface gain, reducing MD on $84\%$ of shapes while keeping outer-surface CD and rendering metrics on par.

\subsection{Latent Width}
\label{sec:width}

\begin{table*}[t]
\centering
\small
\setlength{\tabcolsep}{4pt}
\caption{\textbf{Image-to-3D generation at 512 and 1024.} IoU and angular accuracies are reported in \%, and angular errors in degrees, with the best result per resolution in bold. The 1024 stage is fine-tuned for 5k steps.}
\vspace{-3.5mm}
\label{tab:img23d}
\begin{tabular}{@{}lcccccccccc@{}}
\toprule
Method & IoU$\uparrow$ & PSNR$\uparrow$ & SSIM$\uparrow$ & LPIPS$\downarrow$ & Mean$\downarrow$ & Med.$\downarrow$ & Mean$_\text{B}\!\downarrow$ & $11.25^\circ\!\uparrow$ & $22.5^\circ\!\uparrow$ & $30^\circ\!\uparrow$ \\
\midrule
\multicolumn{11}{@{}l}{\textit{Resolution 512}} \\
TRELLIS.2~\cite{trellis2} & 76.07 & 13.71 & 0.380 & 0.336 & 37.16 & 29.34 & 41.07 & 26.01 & 42.06 & 52.14 \\
Pixal3D~\cite{pixal3d} & 93.32 & 15.48 & 0.452 & 0.244 & 29.19 & 21.00 & 30.16 & 31.83 & 53.90 & 63.97 \\
Pixal3D + \method\ VAE & \cellcolor[rgb]{0.80,0.95,0.78}\textbf{93.94} & \cellcolor[rgb]{0.80,0.95,0.78}\textbf{15.76} & \cellcolor[rgb]{0.80,0.95,0.78}\textbf{0.469} & \cellcolor[rgb]{0.80,0.95,0.78}\textbf{0.228} & \cellcolor[rgb]{0.80,0.95,0.78}\textbf{28.02} & \cellcolor[rgb]{0.80,0.95,0.78}\textbf{20.14} & \cellcolor[rgb]{0.80,0.95,0.78}\textbf{28.76} & \cellcolor[rgb]{0.80,0.95,0.78}\textbf{32.52} & \cellcolor[rgb]{0.80,0.95,0.78}\textbf{55.69} & \cellcolor[rgb]{0.80,0.95,0.78}\textbf{66.05} \\
\midrule
\multicolumn{11}{@{}l}{\textit{Resolution 1024}} \\
TRELLIS.2~\cite{trellis2} & 75.99 & 13.79 & 0.416 & 0.430 & 36.69 & 28.97 & 40.70 & 26.29 & 42.52 & 52.55 \\
Pixal3D~\cite{pixal3d} & \cellcolor[rgb]{0.80,0.95,0.78}\textbf{93.08} & 15.28 & 0.459 & 0.327 & 29.29 & 20.79 & 30.82 & 31.07 & 53.94 & 64.14 \\
Pixal3D + \method\ VAE & 92.54 & \cellcolor[rgb]{0.80,0.95,0.78}\textbf{15.55} & \cellcolor[rgb]{0.80,0.95,0.78}\textbf{0.470} & \cellcolor[rgb]{0.80,0.95,0.78}\textbf{0.315} & \cellcolor[rgb]{0.80,0.95,0.78}\textbf{28.67} & \cellcolor[rgb]{0.80,0.95,0.78}\textbf{20.56} & \cellcolor[rgb]{0.80,0.95,0.78}\textbf{30.62} & \cellcolor[rgb]{0.80,0.95,0.78}\textbf{31.37} & \cellcolor[rgb]{0.80,0.95,0.78}\textbf{54.92} & \cellcolor[rgb]{0.80,0.95,0.78}\textbf{65.26} \\
\bottomrule
\end{tabular}
\vspace{-6mm}
\end{table*}

\begin{table}[t]
\centering
\scriptsize
\setlength{\tabcolsep}{1.7pt}
\caption{\textbf{Effect of latent width under standard decoding} (units follow Tab.~\ref{tab:main}). The best results per setting are shown in bold, and the 64-channel models are fine-tuned from the 32-channel checkpoints for 100k steps.}
\vspace{-3.5mm}
\label{tab:width}
\begin{tabular}{@{}lcccccccc@{}}
\toprule
Model & Ch. & Res. & MD$\downarrow$ & F1$_{10^{-8}}\!\uparrow$ & CD$\downarrow$ & F1$_{10^{-6}}\!\uparrow$ & PSNR$\uparrow$ & LPIPS$\downarrow$ \\
\midrule
\multicolumn{9}{@{}l}{\emph{Toys4k-PBR}} \\
TRELLIS.2-FT & 32 & 512 & 0.0296 & 0.8899 & 0.3677 & 0.9277 & 41.264 & 0.0086 \\
\method & 32 & 512 & 0.0283 & 0.8931 & 0.3673 & 0.9278 & 41.261 & 0.0086 \\
TRELLIS.2-FT & 64 & 512 & 0.0243 & 0.9070 & 0.3575 & 0.9285 & 42.135 & 0.0071 \\
\method & 64 & 512 & \cellcolor[rgb]{0.80,0.95,0.78}\textbf{0.0227} & \cellcolor[rgb]{0.80,0.95,0.78}\textbf{0.9078} & \cellcolor[rgb]{0.80,0.95,0.78}\textbf{0.3500} & \cellcolor[rgb]{0.80,0.95,0.78}\textbf{0.9286} & \cellcolor[rgb]{0.80,0.95,0.78}\textbf{42.512} & \cellcolor[rgb]{0.80,0.95,0.78}\textbf{0.0059} \\
TRELLIS.2-FT & 32 & 1024 & 0.0040 & 0.9704 & 0.3296 & 0.9308 & 48.799 & 0.0024 \\
\method & 32 & 1024 & 0.0038 & 0.9712 & 0.3301 & 0.9308 & 48.807 & 0.0024 \\
TRELLIS.2-FT & 64 & 1024 & 0.0033 & 0.9740 & 0.3262 & \cellcolor[rgb]{0.80,0.95,0.78}\textbf{0.9310} & 49.513 & 0.0021 \\
\method & 64 & 1024 & \cellcolor[rgb]{0.80,0.95,0.78}\textbf{0.0031} & \cellcolor[rgb]{0.80,0.95,0.78}\textbf{0.9745} & \cellcolor[rgb]{0.80,0.95,0.78}\textbf{0.3227} & \cellcolor[rgb]{0.80,0.95,0.78}\textbf{0.9310} & \cellcolor[rgb]{0.80,0.95,0.78}\textbf{49.920} & \cellcolor[rgb]{0.80,0.95,0.78}\textbf{0.0016} \\
\midrule
\multicolumn{9}{@{}l}{\emph{Picked-71}} \\
TRELLIS.2-FT & 32 & 512 & 0.1647 & 0.5277 & 0.4880 & 0.9000 & 29.918 & 0.0275 \\
\method & 32 & 512 & 0.1622 & 0.5348 & 0.4880 & 0.9005 & 29.959 & 0.0273 \\
TRELLIS.2-FT & 64 & 512 & 0.1215 & 0.5766 & 0.4447 & 0.9094 & 31.020 & 0.0223 \\
\method & 64 & 512 & \cellcolor[rgb]{0.80,0.95,0.78}\textbf{0.1167} & \cellcolor[rgb]{0.80,0.95,0.78}\textbf{0.5805} & \cellcolor[rgb]{0.80,0.95,0.78}\textbf{0.4364} & \cellcolor[rgb]{0.80,0.95,0.78}\textbf{0.9104} & \cellcolor[rgb]{0.80,0.95,0.78}\textbf{31.133} & \cellcolor[rgb]{0.80,0.95,0.78}\textbf{0.0215} \\
TRELLIS.2-FT & 32 & 1024 & 0.0222 & 0.7942 & 0.3476 & 0.9319 & 36.676 & 0.0080 \\
\method & 32 & 1024 & 0.0217 & 0.7981 & 0.3448 & 0.9330 & 36.718 & 0.0080 \\
TRELLIS.2-FT & 64 & 1024 & 0.0164 & 0.8316 & 0.3425 & 0.9328 & 37.834 & 0.0066 \\
\method & 64 & 1024 & \cellcolor[rgb]{0.80,0.95,0.78}\textbf{0.0157} & \cellcolor[rgb]{0.80,0.95,0.78}\textbf{0.8340} & \cellcolor[rgb]{0.80,0.95,0.78}\textbf{0.3343} & \cellcolor[rgb]{0.80,0.95,0.78}\textbf{0.9338} & \cellcolor[rgb]{0.80,0.95,0.78}\textbf{37.995} & \cellcolor[rgb]{0.80,0.95,0.78}\textbf{0.0060} \\
\bottomrule
\end{tabular}
\vspace{-6mm}
\end{table}

The corner distances add information to the encoder input, and a 32-channel latent may be too narrow to carry it. To test this, we widen TRELLIS.2-FT and \method\ from 32 to 64 channels per token and fine-tune both from their 250k checkpoints for 100k steps, with the added channels zero-initialized. Table~\ref{tab:width} shows that widening the latent benefits both models, with a larger gain for \method. \method-64 ranks best on all six metrics across both test sets, expanding its MD lead over TRELLIS.2-FT from $4.4\%$ to $6.4\%$ on Toys4k-PBR and from $1.5\%$ to $3.9\%$ on Picked-71, with lower MD on $91\%$ and $100\%$ of shapes. Normal rendering improves as well, with PSNR rising by $0.38$\,dB on Toys4k-PBR, where the two 32-channel models are on par. The added input thus needs higher latent capacity to show its full benefit. When decoded directly at 1024 without retraining, the 64-channel \method\ model again leads, reducing MD by $6.3\%$ on Toys4k-PBR and $4.4\%$ on Picked-71. Given these 64-channel results, we also train 64-channel models from scratch in Supp.~\ref{sec:supp_scratch}, restricting this verification to resolution 256 due to limited resources.

\vspace{-1.5mm}
\subsection{Sign Analysis}
\label{sec:sign}

Flood-fill and winding-number signs are unreliable for open, thin, or self-intersecting meshes. In our data, flood-fill signs label $97\%$ of corners as inside, including both ends of crossed edges, so \method\ reads only the UDF $|s|$ and leaves the sign of $\hat f_i$ unconstrained. Even without any sign loss, $84\%$ of crossed anchor edges change sign, as a sign flip gives the simplest smooth fit to the corner-magnitude and edge-zero terms. As analyzed in Supp.~\ref{sec:supp_sign}, this sign marks local crossings rather than inside or outside.

\vspace{-1.5mm}
\subsection{Image-to-3D Generation}
\label{sec:img23d}

We adapt the image-to-3D model Pixal3D~\cite{pixal3d} by fine-tuning its shape stages on \method\ latents, denoted Pixal3D + \method\ VAE. On Picked-71 under the single-view protocol in Supp.~\ref{sec:supp_img23d}, Tab.~\ref{tab:img23d} shows this combination outperforming both Pixal3D and TRELLIS.2 on all metrics at resolution 512. At resolution 1024, where limited compute resources constrain training to 5k steps, it still surpasses both baselines on all normal and image metrics while trailing Pixal3D slightly in IoU. Following Pixal3D~\cite{pixal3d} on the in-the-wild inputs of Fig.~\ref{fig:wild_a} and seven additional examples in Supp.~Fig.~\ref{fig:wild_b}, hard-surface parts such as the bison's harness rings, chain links, and coat fasteners come out crisper and less noisy than with Pixal3D, whereas TRELLIS~\cite{trellis} and Direct3D-S2~\cite{direct3ds2} lose much of this detail.

\vspace{-1.5mm}
\subsection{Scope and Limitations}
\label{sec:scope}

\method\ has two main limitations. One lies in mesh extraction. Because the mesh is built solely from the O-Voxel attributes while the field only shapes the features predicting them, the field's zero crossings can conflict with the extracted surface, and using the field directly in mesh construction is left for future study. The other concerns training scale. Due to limited computing resources, our main 512 and 1024 models are fine-tuned from the official TRELLIS.2 VAE, while training from scratch is evaluated only at resolution 256 as noted in Sec.~\ref{sec:width}. Full-resolution training from scratch remains open when sufficient compute is available.

\vspace{-0.6mm}
\section{Conclusion}
\label{sec:conclusion}
\vspace{-1mm}

We presented \method, a shape VAE that pairs field-based geometric guidance with field-free mesh extraction. It feeds unsigned corner distances to the encoder, attaches an anchor-based distance field to each active O-Voxel cell, and predicts the dual vertex and split weight from the corner query features while leaving mesh assembly unchanged. At equal training budget and latent width, \method\ lowers all-surface mesh distance on both Toys4k-PBR and Picked-71 relative to TRELLIS.2-FT. Without retraining, the same weights also decode at resolution 1024, cutting mesh distance by $4.9\%$ and $2.1\%$ over this fine-tuned baseline and by $8.4\%$ and $14.4\%$ over the official TRELLIS.2 model. Even though the local field is never contoured, supervising it improves the decoded geometry and lets the decoder use a looser voxel threshold. Expanding the latent to 64 channels further strengthens this advantage, widening the mesh-distance margin over the fine-tuned baseline to $6.4\%$ on Toys4k-PBR and $3.9\%$ on Picked-71 while making \method\ best on every metric. Without sign labels, the learned field also changes sign across most crossed edges, linking its local values to the underlying surface. Together, these results show that auxiliary local distance fields strengthen field-free mesh decoders without changing mesh assembly, particularly when paired with sufficient latent capacity.

\clearpage
\noindent\textbf{LLM Usage Statement.}
We used GPT to assist with text and layout polishing, auxiliary code generation, data preparation, and organizing experimental results. All technical implementations, reported measurements, and scientific claims were verified by the authors.

{\small
\bibliographystyle{ieeenat_fullname}
\bibliography{references}

@inproceedings{trellis2,
  title     = {Native and Compact Structured Latents for {3D} Generation},
  author    = {Xiang, Jianfeng and Chen, Xiaoxue and Xu, Sicheng and Wang, Ruicheng and Lv, Zelong and others},
  booktitle = {CVPR},
  year      = {2026}
}

@inproceedings{trellis,
  title     = {Structured {3D} Latents for Scalable and Versatile {3D} Generation},
  author    = {Xiang, Jianfeng and Lv, Zelong and Xu, Sicheng and Deng, Yu and Wang, Ruicheng and others},
  booktitle = {CVPR},
  year      = {2025}
}

@inproceedings{direct3ds2,
  title     = {{Direct3D-S2}: Gigascale {3D} Generation Made Easy with Spatial Sparse Attention},
  author    = {Wu, Shuang and Lin, Youtian and Zhang, Feihu and Zeng, Yifei and Yang, Yikang and others},
  booktitle = {NeurIPS},
  year      = {2025}
}

@inproceedings{sparc3d,
  title     = {{Sparc3D}: Sparse Representation and Construction for High-Resolution {3D} Shapes Modeling},
  author    = {Li, Zhihao and Wang, Yufei and Zheng, Heliang and Luo, Yihao and Wen, Bihan},
  booktitle = {NeurIPS},
  year      = {2025}
}

@inproceedings{sparseflex,
  title     = {{SparseFlex}: High-Resolution and Arbitrary-Topology {3D} Shape Modeling},
  author    = {He, Xianglong and Zou, Zi-Xin and Chen, Chia-Hao and Guo, Yuan-Chen and Liang, Ding and others},
  booktitle = {ICCV},
  year      = {2025}
}

@inproceedings{topomesh,
  title     = {{TopoMesh}: High-Fidelity Mesh Autoencoding via Topological Unification},
  author    = {Luo, Guan and Li, Xiu and Chen, Rui and Yi, Xuanyu and Lin, Jing and others},
  booktitle = {CVPR},
  year      = {2026}
}

@inproceedings{xcube,
  title     = {{XCube}: Large-Scale {3D} Generative Modeling Using Sparse Voxel Hierarchies},
  author    = {Ren, Xuanchi and Huang, Jiahui and Zeng, Xiaohui and Museth, Ken and Fidler, Sanja and Williams, Francis},
  booktitle = {CVPR},
  year      = {2024}
}

@inproceedings{dora,
  title     = {Dora: Sampling and Benchmarking for {3D} Shape Variational Auto-Encoders},
  author    = {Chen, Rui and Zhang, Jianfeng and Liang, Yixun and Luo, Guan and Li, Weiyu and others},
  booktitle = {CVPR},
  year      = {2025}
}

@inproceedings{deepsdf,
  title     = {{DeepSDF}: Learning Continuous Signed Distance Functions for Shape Representation},
  author    = {Park, Jeong Joon and Florence, Peter and Straub, Julian and Newcombe, Richard and Lovegrove, Steven},
  booktitle = {CVPR},
  year      = {2019}
}

@inproceedings{occnet,
  title     = {Occupancy Networks: Learning {3D} Reconstruction in Function Space},
  author    = {Mescheder, Lars and Oechsle, Michael and Niemeyer, Michael and Nowozin, Sebastian and Geiger, Andreas},
  booktitle = {CVPR},
  year      = {2019}
}

@inproceedings{convonet,
  title     = {Convolutional Occupancy Networks},
  author    = {Peng, Songyou and Niemeyer, Michael and Mescheder, Lars and Pollefeys, Marc and Geiger, Andreas},
  booktitle = {ECCV},
  year      = {2020}
}

@inproceedings{ifnet,
  title     = {Implicit Functions in Feature Space for {3D} Shape Reconstruction and Completion},
  author    = {Chibane, Julian and Alldieck, Thiemo and Pons-Moll, Gerard},
  booktitle = {CVPR},
  year      = {2020}
}

@inproceedings{deepls,
  title     = {Deep Local Shapes: Learning Local {SDF} Priors for Detailed {3D} Reconstruction},
  author    = {Chabra, Rohan and Lenssen, Jan Eric and Ilg, Eddy and Schmidt, Tanner and Straub, Julian and others},
  booktitle = {ECCV},
  year      = {2020}
}

@inproceedings{localimplicitgrid,
  title     = {Local Implicit Grid Representations for {3D} Scenes},
  author    = {Jiang, Chiyu and Sud, Avneesh and Makadia, Ameesh and Huang, Jingwei and Nie{\ss}ner, Matthias and Funkhouser, Thomas},
  booktitle = {CVPR},
  year      = {2020}
}

@inproceedings{ldif,
  title     = {Local Deep Implicit Functions for {3D} Shape},
  author    = {Genova, Kyle and Cole, Forrester and Sud, Avneesh and Sarna, Aaron and Funkhouser, Thomas},
  booktitle = {CVPR},
  year      = {2020}
}

@inproceedings{nsvf,
  title     = {Neural Sparse Voxel Fields},
  author    = {Liu, Lingjie and Gu, Jiatao and Lin, Kyaw Zaw and Chua, Tat-Seng and Theobalt, Christian},
  booktitle = {NeurIPS},
  year      = {2020}
}

@inproceedings{octfield,
  title     = {{OctField}: Hierarchical Implicit Functions for {3D} Modeling},
  author    = {Tang, Jia-Heng and Chen, Weikai and Yang, Jie and Wang, Bo and Liu, Songrun and Yang, Bo and Gao, Lin},
  booktitle = {NeurIPS},
  year      = {2021}
}

@article{dualocnn,
  title   = {Dual Octree Graph Networks for Learning Adaptive Volumetric Shape Representations},
  author  = {Wang, Peng-Shuai and Liu, Yang and Tong, Xin},
  journal = {ACM Transactions on Graphics},
  volume  = {41},
  number  = {4},
  pages   = {103:1--103:14},
  year    = {2022}
}

@article{nmc,
  title   = {Neural Marching Cubes},
  author  = {Chen, Zhiqin and Zhang, Hao},
  journal = {ACM Transactions on Graphics},
  volume  = {40},
  number  = {6},
  year    = {2021}
}

@article{ndc,
  title   = {Neural Dual Contouring},
  author  = {Chen, Zhiqin and Tagliasacchi, Andrea and Funkhouser, Thomas and Zhang, Hao},
  journal = {ACM Transactions on Graphics},
  volume  = {41},
  number  = {4},
  year    = {2022}
}

@inproceedings{sdc,
  title     = {Self-Supervised Dual Contouring},
  author    = {Sundararaman, Ramana and Klokov, Roman and Ovsjanikov, Maks},
  booktitle = {CVPR},
  year      = {2024}
}

@inproceedings{deftet,
  title     = {Learning Deformable Tetrahedral Meshes for {3D} Reconstruction},
  author    = {Gao, Jun and Chen, Wenzheng and Xiang, Tommy and Tsang, Clement Fuji and Jacobson, Alec and others},
  booktitle = {NeurIPS},
  year      = {2020}
}

@inproceedings{dmtet,
  title     = {Deep Marching Tetrahedra: A Hybrid Representation for High-Resolution {3D} Shape Synthesis},
  author    = {Shen, Tianchang and Gao, Jun and Yin, Kangxue and Liu, Ming-Yu and Fidler, Sanja},
  booktitle = {NeurIPS},
  year      = {2021}
}

@article{flexicubes,
  title   = {Flexible Isosurface Extraction for Gradient-Based Mesh Optimization},
  author  = {Shen, Tianchang and Munkberg, Jacob and Hasselgren, Jon and Yin, Kangxue and Wang, Zian and others},
  journal = {ACM Transactions on Graphics},
  volume  = {42},
  number  = {4},
  year    = {2023}
}

@inproceedings{odc,
  title     = {Occupancy-Based Dual Contouring},
  author    = {Hwang, Jisung and Sung, Minhyuk},
  booktitle = {ACM SIGGRAPH Asia Conference Papers},
  year      = {2024},
  doi       = {10.1145/3680528.3687581}
}

@article{ultrashape,
  title   = {{UltraShape 1.0}: High-Fidelity {3D} Shape Generation via Scalable Geometric Refinement},
  author  = {Jia, Tanghui and Yan, Dongyu and Hao, Dehao and Li, Yang and Zhang, Kaiyi and others},
  journal = {arXiv preprint arXiv:2512.21185},
  year    = {2025}
}

@inproceedings{supersdf,
  title     = {{SuperSDF}: Sparse {SDF} Super-Resolution for Surface Extraction},
  author    = {Panwar, Sagar and Maruani, Nissim and Loscos, C{\'e}line and Desbrun, Mathieu and Alliez, Pierre},
  booktitle = {ACM SIGGRAPH Conference Papers},
  year      = {2026},
  doi       = {10.1145/3799902.3811176}
}

@inproceedings{dmc,
  title     = {Deep Marching Cubes: Learning Explicit Surface Representations},
  author    = {Liao, Yiyi and Donn{\'e}, Simon and Geiger, Andreas},
  booktitle = {CVPR},
  year      = {2018}
}

@inproceedings{meshsdf,
  title     = {{MeshSDF}: Differentiable Iso-Surface Extraction},
  author    = {Remelli, Edoardo and Lukoianov, Artem and Richter, Stephan R. and Guillard, Benoit and Bagautdinov, Timur and Baque, Pierre and Fua, Pascal},
  booktitle = {NeurIPS},
  year      = {2020}
}

@article{deepmesh,
  title   = {{DeepMesh}: Differentiable Iso-Surface Extraction},
  author  = {Guillard, Benoit and Remelli, Edoardo and Lukoianov, Artem and Yvernay, Pierre and Richter, Stephan R. and others},
  journal = {IEEE Transactions on Pattern Analysis and Machine Intelligence},
  volume  = {46},
  number  = {11},
  pages   = {7072--7087},
  year    = {2024}
}

@inproceedings{toys4k,
  title     = {Using Shape to Categorize: Low-Shot Learning with an Explicit Shape Bias},
  author    = {Stojanov, Stefan and Thai, Anh and Rehg, James M.},
  booktitle = {CVPR},
  year      = {2021}
}

@inproceedings{lpips,
  title     = {The Unreasonable Effectiveness of Deep Features as a Perceptual Metric},
  author    = {Zhang, Richard and Isola, Phillip and Efros, Alexei A. and Shechtman, Eli and Wang, Oliver},
  booktitle = {CVPR},
  year      = {2018}
}

@article{ssim,
  title   = {Image Quality Assessment: From Error Visibility to Structural Similarity},
  author  = {Wang, Zhou and Bovik, Alan C. and Sheikh, Hamid R. and Simoncelli, Eero P.},
  journal = {IEEE Transactions on Image Processing},
  volume  = {13},
  number  = {4},
  pages   = {600--612},
  year    = {2004}
}

@inproceedings{adamw,
  title     = {Decoupled Weight Decay Regularization},
  author    = {Loshchilov, Ilya and Hutter, Frank},
  booktitle = {ICLR},
  year      = {2019}
}

@inproceedings{nerf,
  title     = {{NeRF}: Representing Scenes as Neural Radiance Fields for View Synthesis},
  author    = {Mildenhall, Ben and Srinivasan, Pratul P. and Tancik, Matthew and Barron, Jonathan T. and Ramamoorthi, Ravi and Ng, Ren},
  booktitle = {ECCV},
  year      = {2020}
}

@book{bootstrap,
  title     = {An Introduction to the Bootstrap},
  author    = {Efron, Bradley and Tibshirani, Robert J.},
  publisher = {Chapman \& Hall},
  address   = {New York},
  year      = {1993}
}

@inproceedings{focal,
  title     = {Focal Loss for Dense Object Detection},
  author    = {Lin, Tsung-Yi and Goyal, Priya and Girshick, Ross and He, Kaiming and Doll{\'a}r, Piotr},
  booktitle = {ICCV},
  year      = {2017}
}

@article{marchingcubes,
  title   = {Marching Cubes: A High Resolution {3D} Surface Construction Algorithm},
  author  = {Lorensen, William E. and Cline, Harvey E.},
  journal = {ACM SIGGRAPH Computer Graphics},
  volume  = {21},
  number  = {4},
  pages   = {163--169},
  year    = {1987}
}

@article{dualcontouring,
  title   = {Dual Contouring of {Hermite} Data},
  author  = {Ju, Tao and Losasso, Frank and Schaefer, Scott and Warren, Joe},
  journal = {ACM Transactions on Graphics},
  volume  = {21},
  number  = {3},
  pages   = {339--346},
  year    = {2002}
}

@inproceedings{vae,
  title     = {Auto-Encoding Variational {Bayes}},
  author    = {Kingma, Diederik P. and Welling, Max},
  booktitle = {ICLR},
  year      = {2014}
}

@inproceedings{ldm,
  title     = {High-Resolution Image Synthesis with Latent Diffusion Models},
  author    = {Rombach, Robin and Blattmann, Andreas and Lorenz, Dominik and Esser, Patrick and Ommer, Bj{\"o}rn},
  booktitle = {CVPR},
  year      = {2022}
}

@inproceedings{flowmatching,
  title     = {Flow Matching for Generative Modeling},
  author    = {Lipman, Yaron and Chen, Ricky T. Q. and Ben-Hamu, Heli and Nickel, Maximilian and Le, Matt},
  booktitle = {ICLR},
  year      = {2023}
}

@inproceedings{log3d,
  title     = {{LoG3D}: Ultra-High-Resolution {3D} Shape Modeling via Local-to-Global Partitioning},
  author    = {Yang, Xinran and Lai, Shuichang and Lyu, Jiangjing and Li, Hongjie and Pan, Bowen and others},
  booktitle = {CVPR},
  year      = {2026}
}

@article{3dshape2vecset,
  title   = {{3DShape2VecSet}: A {3D} Shape Representation for Neural Fields and Generative Diffusion Models},
  author  = {Zhang, Biao and Tang, Jiapeng and Nie{\ss}ner, Matthias and Wonka, Peter},
  journal = {ACM Transactions on Graphics},
  volume  = {42},
  number  = {4},
  year    = {2023}
}

@article{clay,
  title   = {{CLAY}: A Controllable Large-scale Generative Model for Creating High-quality {3D} Assets},
  author  = {Zhang, Longwen and Wang, Ziyu and Zhang, Qixuan and Qiu, Qiwei and Pang, Anqi and others},
  journal = {ACM Transactions on Graphics},
  volume  = {43},
  number  = {4},
  year    = {2024}
}

@article{hunyuan3d2,
  title   = {{Hunyuan3D 2.0}: Scaling Diffusion Models for High Resolution Textured {3D} Assets Generation},
  author  = {Zhao, Zibo and Lai, Zeqiang and Lin, Qingxiang and Zhao, Yunfei and Liu, Haolin and others},
  journal = {arXiv preprint arXiv:2501.12202},
  year    = {2025}
}

@article{triposg,
  title   = {{TripoSG}: High-Fidelity {3D} Shape Synthesis Using Large-Scale Rectified Flow Models},
  author  = {Li, Yangguang and Zou, Zi-Xin and Liu, Zexiang and Wang, Dehu and Liang, Yuan and others},
  journal = {IEEE Transactions on Pattern Analysis and Machine Intelligence},
  year    = {2025},
  doi     = {10.1109/TPAMI.2025.3633512}
}

@inproceedings{dcsdf,
  title     = {Dual Contouring of Signed Distance Data},
  author    = {Carrera, Xiana and Wang, Ningna and Batty, Christopher and Stein, Oded and Sell{\'a}n, Silvia},
  booktitle = {ACM SIGGRAPH Conference Papers},
  year      = {2026},
  doi       = {10.1145/3799902.3811116}
}

@article{anysurf,
  title   = {{AnySurf}: Any Surface Generation with Directed Edge},
  author  = {Shi, Wenda and Pan, Chenyuan and Zhang, Dengming and Song, Yiren and Zhang, Biao and Zou, Xingxing},
  journal = {arXiv preprint arXiv:2605.26149},
  year    = {2026}
}

@inproceedings{faithc,
  title     = {Faithful Contouring: Near-Lossless {3D} Voxel Representation Free from Iso-surface},
  author    = {Luo, Yihao and He, Xianglong and Pan, Chuanyu and Chen, Yiwen and Wu, Jiaqi and others},
  booktitle = {CVPR},
  year      = {2026}
}

@inproceedings{sald,
  title     = {{SALD}: Sign Agnostic Learning with Derivatives},
  author    = {Atzmon, Matan and Lipman, Yaron},
  booktitle = {ICLR},
  year      = {2021}
}

@inproceedings{nsd,
  title     = {Neural Surface Detection for Unsigned Distance Fields},
  author    = {Stella, Federico and Talabot, Nicolas and Le, Hieu and Fua, Pascal},
  booktitle = {ECCV},
  year      = {2024}
}

@article{pixal3d,
  title   = {{Pixal3D}: Pixel-Aligned {3D} Generation from Images},
  author  = {Li, Dong-Yang and Zhao, Wang and Chen, Yuxin and Hu, Wenbo and Guo, Meng-Hao and Zhang, Fang-Lue and Shan, Ying and Hu, Shi-Min},
  journal = {arXiv preprint arXiv:2605.10922},
  year    = {2026}
}
}

\clearpage
\hypersetup{pageanchor=false}
\setcounter{page}{1}
\maketitlesupplementary
\appendix
\renewcommand{\dblfloatpagefraction}{0.5}

\section{Detailed Mechanism}
\label{sec:supp_mechanism}

\begin{figure*}[t]
    \centering
    \includegraphics[width=\textwidth]{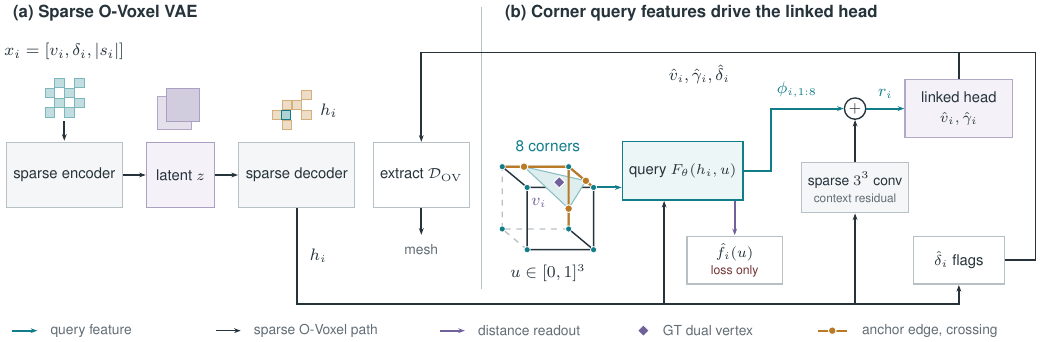}
    \caption{\textbf{Detailed mechanism of \method.} (a) The sparse O-Voxel VAE takes $x_i$ from Eq.~\eqref{eq:input} and decodes the cell feature $h_i$ where \method\ operates. (b) The shared query operator of Eq.~\eqref{eq:field} maps $h_i$ and each corner to $\phi_{i,1:8}$, which are summed with a sparse $3^3$ convolution context residual into $r_i$ (Eq.~\eqref{eq:link}) for the linked head to predict $\hat v_i$ and $\hat\gamma_i$, while the readout $\hat f_i$ is supervised only during training without contouring and the flags $\hat\delta_i$ retain a separate head on $h_i$. Arrows indicate the forward data paths. Training gradients flow backward along them, except that Eq.~\eqref{eq:dual} applies $\sg[\cdot]$ to $\hat s_i$ so that $\mathcal L_{\mathrm{pred}}$ updates only the linked vertex path.}
    \label{fig:mechanism}
\end{figure*}

Figure~\ref{fig:mechanism} expands the overview of Fig.~\ref{fig:overview} into the full sparse VAE and the data paths of one active cell.

\section{Masks of the Local Terms}
\label{sec:supp_masks}

Each masked mean averages over valid entries only.
\begin{itemize}[leftmargin=*,nosep]
  \item $\mathcal L_{\mathrm{mag}}$ (L1) averages over all $8|\mathcal C|$ corner entries.
  \item $\mathcal V_E$ (edge zero) keeps anchor edges $(i,e)$ whose ground-truth intersection flag is true, whose crossing count is exactly one, and whose crossing parameter satisfies $t_{ie}\in[0,1]$. The anchor edges are the three O-Voxel edges of the cell, one per axis, that meet at its corner $(1,1,1)$ and carry its intersection flags $\delta_i$~\cite{trellis2}, so the three query points are $u^\star_{i1}=(t_{i1},1,1)$, $u^\star_{i2}=(1,t_{i2},1)$, and $u^\star_{i3}=(1,1,t_{i3})$.
  \item $\mathcal V_G$ (ground-truth dual) keeps cells with at least one ground-truth intersected anchor edge whose dual point lies in $[0,1]^3$.
  \item $\mathcal V_P$ (predicted dual) additionally requires the predicted vertex $\hat v_i$ to lie in $[0,1]^3$. Out-of-cell points are masked rather than clamped, so a vertex predicted outside its cell under Eq.~\eqref{eq:nativeheads} is never penalized by this term.
\end{itemize}

\section{Training Details}
\label{sec:supp_schedule}

TRELLIS.2-FT and \method\ start from the official TRELLIS.2 model and use its fine-tuning configuration except that $\lambda_{\mathrm{sub}}$ is raised from $0.1$ to $0.2$. Both use AdamW~\cite{adamw} with a constant learning rate of $10^{-5}$, no weight decay, a total batch size of 128, and 250k training steps, evaluating with exponential-moving-average weights at decay $0.9999$.

\method is trained in two stages.
\begin{enumerate}[leftmargin=*,nosep]
  \item \textbf{Cold start (50k steps).} Only the new parameters are updated, namely the eight distance-input columns of the encoder's input layer (keeping the six native input columns fixed), the query operator and its distance readout, the context residual, and the linked head. All pretrained parameters stay frozen so that the new modules adapt to the pretrained features before perturbing them.
  \item \textbf{Full fine-tuning.} All encoder and decoder parameters are then trained jointly.
\end{enumerate}

\emph{Loss weights.} The base loss weights in Eq.~\eqref{eq:base} are $\lambda_{\mathrm{sub}}=0.2$, $\lambda_{\mathrm{int}}=0.1$, $\lambda_{\mathrm{vert}}=0.01$, $\lambda_{\mathrm{depth}}=10$, and $\lambda_{\mathrm{KL}}=10^{-6}$, with $\mathcal L_{\mathrm{normal}}=\mathcal L_{\mathrm{L1}}+0.2(1-\mathrm{SSIM})+0.2\mathcal L_{\mathrm{LPIPS}}$. The local loss weights in Eq.~\eqref{eq:total} are $\lambda_{\mathrm{mag}}=0.1$, $\lambda_{\mathrm{edge}}=0.02$, and $\lambda_{\mathrm{gt}}=\lambda_{\mathrm{pred}}=0.001$.

\emph{Context residual.} Before the linked head, a sparse $3^3$ convolution of the decoder features, followed by SiLU and a linear projection, is added to $r_i$ in Eq.~\eqref{eq:link}.

\emph{Latent width 64.} As introduced in Sec.~\ref{sec:width}, both 64-channel models start from the 250k 32-channel checkpoints. The added latent channels are zero-initialized in the encoder's posterior head and the decoder's input projection, and training continues for 100k steps at resolution 512.

\section{Evaluation Details}
\label{sec:supp_eval}

\paragraph{Metrics.}
Ground truth and prediction use the same axis order and one shared transform that centers the ground-truth bounding box and scales its longest side to one. All-surface MD averages squared nearest-neighbor distances in both directions between one million points sampled from each mesh. On the same point sets,
\begin{gather}
\mathrm{F1}=\frac{2\,\mathrm{prec}\cdot\mathrm{rec}}{\mathrm{prec}+\mathrm{rec}},\nonumber\\
\mathrm{prec}=\tfrac{|\{d^2_{\mathrm{pred}\to\mathrm{gt}}<\epsilon\}|}{N_{\mathrm{pred}}},\quad
\mathrm{rec}=\tfrac{|\{d^2_{\mathrm{gt}\to\mathrm{pred}}<\epsilon\}|}{N_{\mathrm{gt}}},
\label{eq:md_f1}
\end{gather}
with $\epsilon=10^{-8}$. Outer-surface CD and its F1 ($\epsilon=10^{-6}$) use up to 1.5 million points back-projected from 100 depth renders at $512^2$. Rendered-normal PSNR and VGG LPIPS are computed at $512^2$ from four views (yaw $30/120/210/300^\circ$, pitch $30^\circ$), evaluating PSNR inside the ground-truth foreground mask and LPIPS over the full frame. One evaluator version scores every model on every shape, except that the Dora rows of Tab.~\ref{tab:main} omit four Toys4k-PBR shapes without sharp edges, which Dora's sampling requires.

\paragraph{Reference model.}
The TRELLIS.2 row of Tab.~\ref{tab:main} is the unmodified official shape autoencoder with 32 latent channels, decoded with the native subdivision threshold $0$ and scored by the same evaluator, normalization, and ground truth as the fine-tuned models, which start from this checkpoint under the schedule in Sec.~\ref{sec:supp_schedule}. The 1024 rows of TRELLIS.2, TRELLIS.2-FT, and \method\ use the same weights as at 512 and change only the decoding resolution.

\paragraph{Other methods.}
TRELLIS, Dora, Direct3D-S2, and TripoSF are evaluated using their released shape autoencoders with their own preprocessing and scored by the same evaluator. We decode TRELLIS at its native resolution of 256, Direct3D-S2 with its 512 and 1024 models, TripoSF (the released SparseFlex model) at 512 and 1024, and Dora on a 512 grid using 2K or 4K latent tokens because it has no fixed output grid.

\paragraph{Outer-surface CD sampling.}
TRELLIS.2 back-projects 100 depth renders and randomly samples one million points for its outer-surface CD. We keep every setting unchanged except that we sample 1.5 million points. This CD averages squared nearest-neighbor distances between visible points, and differences between models arise mainly in the prediction-to-ground-truth direction, namely from predicted visible points lying far from the ground truth. Because detailed predictions spread such points across many small regions that one million points sample sparsely, a detailed prediction can be penalized unfairly, whereas 1.5 million points cover these regions more densely. All models in Tab.~\ref{tab:main} use the same 1.5 million points.

To check that our evaluator agrees with TRELLIS.2, we score the official model under both sampling settings in Tab.~\ref{tab:supp_align}. With one million points, our CD and its F1 are close to the published values, and MD and its F1, which use the same sampling in both evaluations, match closely. The last row changes only the CD sampling, so the geometric differences in Tab.~\ref{tab:main} are measured by an evaluator aligned with TRELLIS.2.

\begin{table}[ht]
\centering
\scriptsize
\setlength{\tabcolsep}{2.4pt}
\caption{\textbf{Official TRELLIS.2} evaluated on Toys4k-PBR at resolution 512 (units follow Tab.~\ref{tab:main}), compared with values published in Tab.~1 of~\cite{trellis2}.}
\label{tab:supp_align}
\begin{tabular}{@{}lcccccc@{}}
\toprule
CD points & MD$\downarrow$ & F1$_{10^{-8}}\!\uparrow$ & CD$\downarrow$ & F1$_{10^{-6}}\!\uparrow$ & PSNR$\uparrow$ & LPIPS$\downarrow$ \\
\midrule
Published (1M) & 0.0323 & 0.888  & 0.5890 & 0.851  & 39.54 & 0.013 \\
Ours, 1M & 0.0321 & 0.8875 & 0.6008 & 0.8585 & 39.114 & 0.0178 \\
Ours, 1.5M & 0.0321 & 0.8875 & 0.4130 & 0.9269 & 39.114 & 0.0178 \\
\bottomrule
\end{tabular}
\end{table}

\section{Where the Gain Shows}
\label{sec:supp_why}

\begin{table}[tb]
\centering
\scriptsize
\setlength{\tabcolsep}{3.2pt}
\caption{\textbf{Share of shapes (\%) on which \method\ beats TRELLIS.2-FT} at 32 latent channels. Bold entries indicate that the 95\% paired bootstrap interval of the mean difference excludes zero.}
\label{tab:winrates}
\begin{tabular}{@{}l c c cccccc@{}}
\toprule
 & & & \multicolumn{2}{c}{All surface} & \multicolumn{2}{c}{Outer surface} & \multicolumn{2}{c}{Normal} \\
\cmidrule(lr){4-5}\cmidrule(lr){6-7}\cmidrule(l){8-9}
Set & Res. & Dec. & MD & F1 & CD & F1 & PSNR & LPIPS \\
\midrule
Toys4k-PBR & 512 & std. & \textbf{96} & \textbf{91} & 58 & 51 & 53 & 48 \\
 & 512 & cal. & \textbf{96} & \textbf{92} & 62 & \textbf{58} & \textbf{67} & \textbf{56} \\
 & 1024 & std. & \textbf{98} & \textbf{83} & 52 & 49 & 58 & 50 \\
 & 1024 & cal. & \textbf{98} & \textbf{85} & 51 & 49 & \textbf{68} & \textbf{60} \\
\midrule
Picked-71 & 512 & std. & \textbf{86} & \textbf{94} & 63 & \textbf{68} & \textbf{61} & \textbf{62} \\
 & 512 & cal. & \textbf{94} & \textbf{97} & \textbf{70} & \textbf{72} & \textbf{75} & \textbf{69} \\
 & 1024 & std. & \textbf{93} & \textbf{93} & 58 & 52 & \textbf{85} & 66 \\
 & 1024 & cal. & \textbf{94} & \textbf{93} & 61 & 49 & \textbf{87} & \textbf{82} \\
\bottomrule
\end{tabular}
\end{table}

Table~\ref{tab:winrates} compares \method\ and TRELLIS.2-FT shape by shape on every metric. With 32 latent channels, the gain is largest and most consistent in all-surface MD and its F1, which are significantly better in every setting. The gain also extends beyond all-surface geometry. On Picked-71, whose shapes carry more visible detail, normal renderings improve significantly in every setting, most clearly in PSNR at 1024, while on Toys4k-PBR they improve under calibrated decoding. Outer-surface CD and its F1 change the least, remaining mostly on par with small significant gains only at 512. Three properties of the method are consistent with this pattern, although we do not test them separately.
\begin{enumerate}[leftmargin=*,nosep]
  \item \textbf{Supervision on hidden surfaces.} The magnitude, edge-zero, and dual-point terms act on every active cell, covering both interior and occluded surfaces. By contrast, the rendering losses, outer-surface CD, and normal metrics evaluate only the visible surface. All-surface MD and its F1 score are the only metrics that also measure the hidden geometry.
  \item \textbf{Vertex tied to a sub-voxel surface position.} The dual vertex and split weight are decoded from the same corner query features whose field is trained under Eqs.~\eqref{eq:edge} and~\eqref{eq:dualgt} to approach zero at the surface, while $\mathcal L_{\mathrm{pred}}$ drives the field value at the predicted vertex to match that at the ground-truth vertex. Because the MD-F1 threshold corresponds to about $0.05$ voxel, it is fine enough to resolve this sub-voxel placement, and Fig.~\ref{fig:qual} illustrates where the error drops. On the visible surface, normal maps reflect this refined placement in detailed regions, as seen on Picked-71, whereas the outer-surface F1 threshold, which is ten times coarser at about $0.5$ voxel at resolution $512$, cannot resolve it.
  \item \textbf{Position in the input.} The eight unsigned corner distances directly provide the encoder with the surface position inside each cell.
\end{enumerate}
The auxiliary-field ablation in Tab.~\ref{tab:ablations} shows that the field already helps as a loss and that linking its query features to the vertex adds a further all-surface gain, in line with item 2. Under standard decoding, the input-only variant raises F1 but leaves MD at the TRELLIS.2-FT level, so item 3 alone does not reproduce the MD gain.

This pattern shows where the gain appears first, not its limit. Under calibrated decoding in Tab.~\ref{tab:calib}, which keeps more borderline voxels, \method\ also gains in the rendering metrics on both sets and matches or exceeds TRELLIS.2-FT on every metric at 512. With a 64-channel latent, which leaves room for the added corner-distance input, it is best on all six metrics on both test sets, including outer-surface CD and the rendering metrics, as reported in Tab.~\ref{tab:width} and Sec.~\ref{sec:width} of the main paper.

\section{Additional Results}
\label{sec:supp_qual}

\begin{figure*}[tb]
    \centering
    \includegraphics[width=\textwidth]{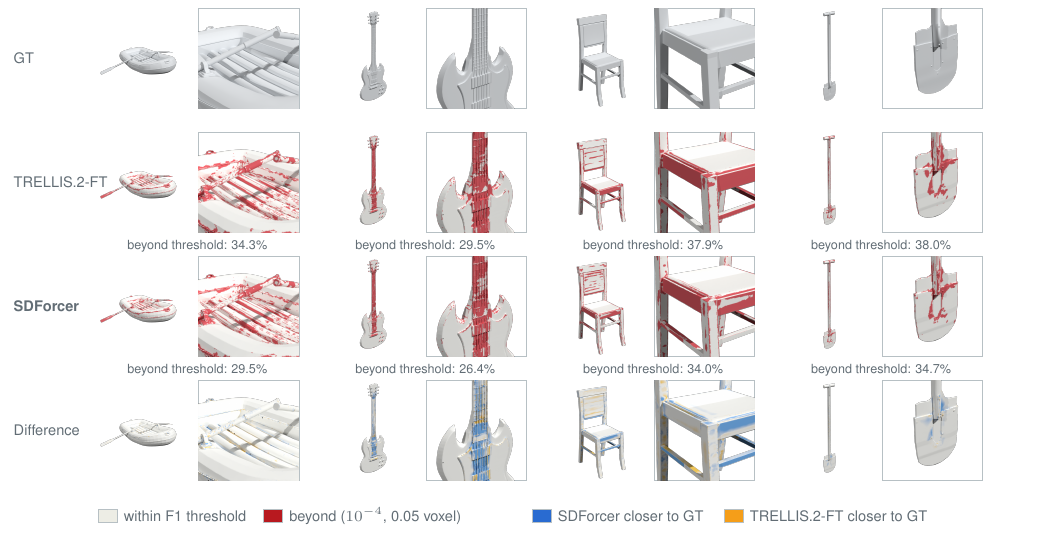}
    \caption{\textbf{Spatial distribution of surface errors} under calibrated decoding. Red highlights vertices exceeding the MD-F1 threshold (with their area share reported below each render), and the difference row shows where \method\ is closer to (blue) or farther from (amber) the ground truth than TRELLIS.2-FT.}
    \label{fig:qual}
\end{figure*}

\begin{figure*}[tb]
    \centering
    \includegraphics[width=\textwidth]{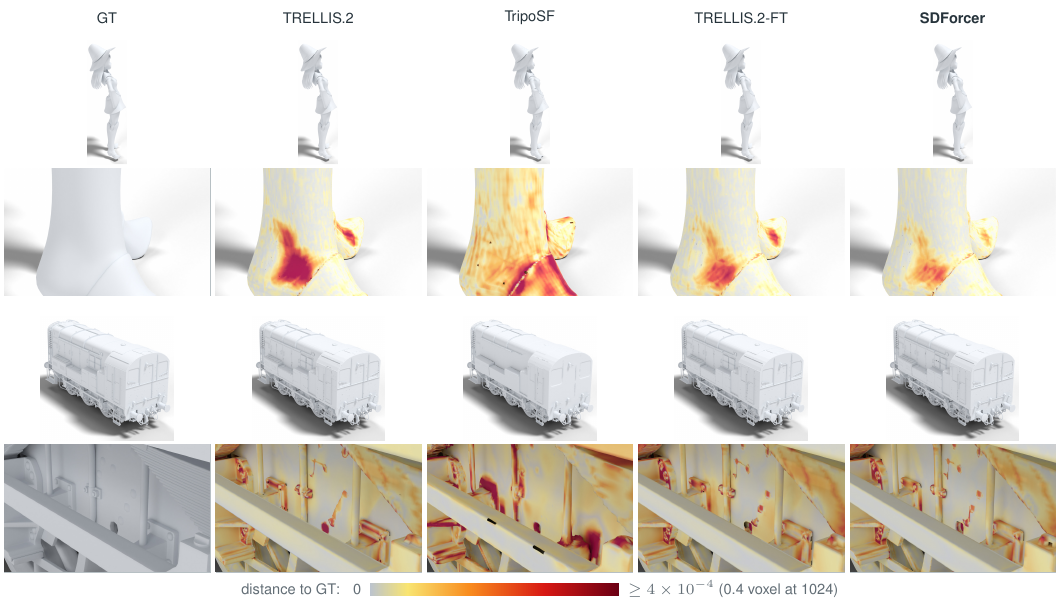}
    \caption{\textbf{Reconstruction at resolution 1024} on Picked-71 using models trained at 512. Bottom zooms are colored by distance to the ground truth, with dark red marking errors of at least four times the MD-F1 threshold.}
    \label{fig:compare1024}
\end{figure*}

\begin{figure*}[p]
    \centering
    \includegraphics[width=\textwidth]{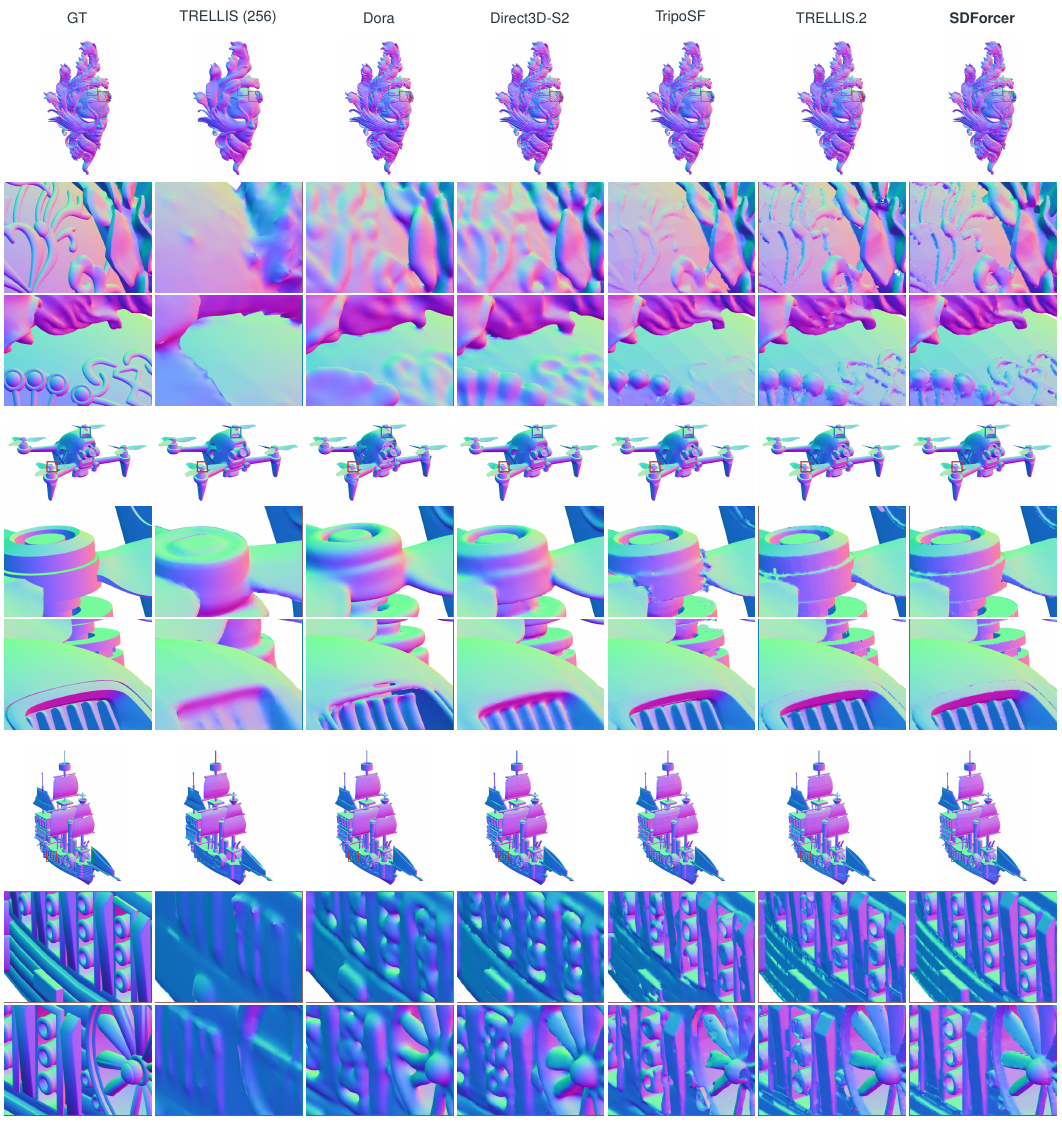}
    \caption{\textbf{Qualitative comparison on Picked-71}, as in Fig.~\ref{fig:wukong}.}
    \label{fig:supp_focus_a}
\end{figure*}

\begin{figure*}[p]
    \centering
    \includegraphics[width=\textwidth]{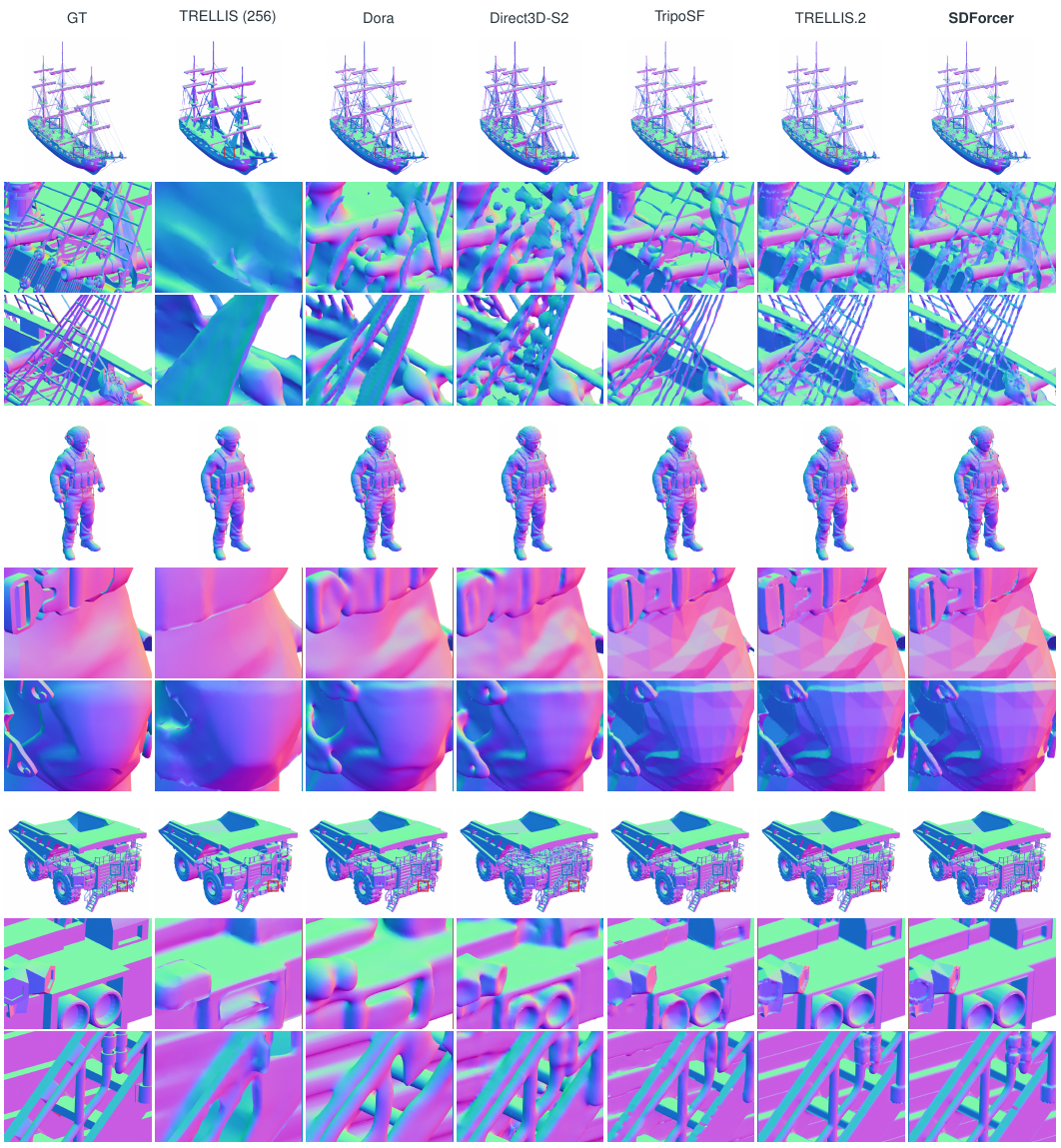}
    \caption{\textbf{Qualitative comparison on Picked-71}, as in Fig.~\ref{fig:wukong}.}
    \label{fig:supp_focus_b}
\end{figure*}

Figure~\ref{fig:qual} shows where the surface error changes on Toys4k-PBR under calibrated decoding at resolution 512. Figure~\ref{fig:compare1024} compares Picked-71 reconstructions at resolution 1024 with error maps, and Figs.~\ref{fig:supp_focus_a} and~\ref{fig:supp_focus_b} compare all methods on six more Picked-71 shapes, as in Fig.~\ref{fig:wukong} of the main paper.

\paragraph{Limits of the O-Voxel parameterization.}
O-Voxel places one dual vertex in each active cell, so at resolution 1024 relief strokes and ropes thinner than a cell come out voxel-wide for every O-Voxel decoder regardless of its predictions, as seen in the mask relief in the top row of Fig.~\ref{fig:supp_focus_a} and the ship rigging in the top row of Fig.~\ref{fig:supp_focus_b}. The parameterization and its resolution therefore bound the final quality of both TRELLIS.2 and \method. Calibrated decoding, which keeps more borderline voxels, recovers slightly more of these thin structures and lowers outer-surface CD while improving rendering metrics in Tab.~\ref{tab:calib}. Going beyond this bound requires a finer resolution~\cite{log3d}, part-based generation, or a different surface extraction scheme such as FaithC~\cite{faithc}.

\section{Training from Scratch}
\label{sec:supp_scratch}

This section expands the 64-channel study in Sec.~\ref{sec:width} of the main paper. Given those results, we also train the baseline and \method\ with 64 latent channels from scratch instead of fine-tuning from the official TRELLIS.2 VAE. With limited resources, both are trained only at resolution 256 and for 65k steps, a short schedule meant to verify that \method\ also converges when trained from scratch. Its training loss decreases faster than the baseline's, and in Tab.~\ref{tab:scratch} it already outperforms the baseline on all six metrics on Toys4k-PBR with standard decoding.

\begin{table}[t]
\centering
\scriptsize
\setlength{\tabcolsep}{2.2pt}
\caption{\textbf{Training from scratch} with 64 latent channels at resolution 256 on Toys4k-PBR under standard decoding (units follow Tab.~\ref{tab:main}).}
\label{tab:scratch}
\begin{tabular}{@{}lcccccc@{}}
\toprule
Model & MD$\downarrow$ & F1$_{10^{-8}}\!\uparrow$ & CD$\downarrow$ & F1$_{10^{-6}}\!\uparrow$ & PSNR$\uparrow$ & LPIPS$\downarrow$ \\
\midrule
Baseline & 0.2392 & 0.5804 & 0.6393 & 0.8987 & 31.487 & 0.0426 \\
\method & \cellcolor[rgb]{0.80,0.95,0.78}\textbf{0.2218} & \cellcolor[rgb]{0.80,0.95,0.78}\textbf{0.5898} & \cellcolor[rgb]{0.80,0.95,0.78}\textbf{0.5694} & \cellcolor[rgb]{0.80,0.95,0.78}\textbf{0.9021} & \cellcolor[rgb]{0.80,0.95,0.78}\textbf{32.381} & \cellcolor[rgb]{0.80,0.95,0.78}\textbf{0.0347} \\
\bottomrule
\end{tabular}
\end{table}

\section{Sign Analysis Details}
\label{sec:supp_sign}

This section expands the sign analysis in Sec.~\ref{sec:sign} of the main paper. Inside/outside signs from either flood fill or winding numbers are unreliable for open, thin, and self-intersecting meshes, and the flood-fill signs in our data assign both ends of a crossed edge the same label. Prior work recovers signs from unsigned distances in other ways, such as SALD~\cite{sald}, which regresses unsigned distances and their gradients with a sign-agnostic loss whose minima are signed implicit functions, and Neural Surface Detection~\cite{nsd}, which trains a network on watertight SDFs to assign pseudo-signs to a UDF. \method\ instead exploits the O-Voxel edge annotations marking which anchor edges the surface crosses and where. Because the magnitude loss keeps both corners of a crossed edge away from zero while the edge term pins the field to zero at the crossing, a sign change offers the simplest smooth fit, since keeping one sign would require a sharp bend at the crossing. The resulting sign is therefore relative within each cell.

\begin{table}[t]
\centering
\footnotesize
\setlength{\tabcolsep}{2.4pt}
\caption{\textbf{Sign behavior of the local field} (training-log medians over the second half of training).
Crossing accuracy measures the share of crossed anchor edges whose endpoint values differ in sign (monitored without
supervision), and rows (a)--(d) denote resolution-256 runs.}
\label{tab:sign}
\begin{tabular}{@{}cllcc@{}}
\toprule
 & Scalar readout & Sign loss & Field & Cross.\ acc. \\
\midrule
(a) & $M\tanh(z)$ & none & $\to0$ & 0.20 \\
(b) & $M\tanh(z)$ & sign change, $z$ & nonzero & 0.99 \\
\midrule
(c) & $M\tanh(z)$ & none & $\to0$ & 0.58 \\
(d) & direct $\hat s$ & none & $|\hat s|/|s|=0.94$ & 0.86 \\
\midrule
\method & direct $\hat s$ & none & $|\hat s|/|s|=1.00$ & 0.84 \\
\bottomrule
\end{tabular}
\end{table}

\paragraph{Global signs are unreliable.}
The stored corner signs come from one global flood fill over a one-voxel occupancy mask. Every corner the model reads lies in that mask's shell, so the fill labels almost all of them as inside (about $97\%$ negative), including both ends of edges the surface crosses, although a crossing should separate two different signs. A winding-number sign would avoid this shell effect, yet it still fails on open, thin, or single-sheet parts where inside and outside are undefined, as discussed below under sign-change losses. \method\ therefore discards the stored signs so that the encoder reads only the UDF $|s|$, no loss uses them, and the sign of $\hat f_i$ stays free.

\paragraph{Separate sign and magnitude collapse.}
A natural alternative factorizes the scalar as $\hat s=M\tanh(z)$, fits $M$ to $|s|$, and leaves the sign to a logit $z$. Without trustworthy sign labels, nothing keeps $z$ away from zero, so the network takes the cheapest route by matching $M$ to $|s|$ while driving $z\to0$. As $\tanh(z)\to0$, the composed field collapses to zero. Because a zero field satisfies the edge-zero and dual-point terms trivially, every local loss keeps decreasing even though the field carries no geometry. Rows (a) and (c) of Tab.~\ref{tab:sign} illustrate this collapse, as the sign logits shrink to about $10^{-7}$, a sign classifier read from them stays at chance (loss $\ln2$), and the composed value at edge crossings drops to $10^{-5}$--$10^{-8}$. Crossing accuracy then merely reads the signs of numerically zero values and drifts below or near chance. A product-form crossing loss cannot pull the field back, because its gradient for one endpoint is proportional to the other endpoint's value and vanishes at zero. Only a margin loss applied directly to $z$ restores the crossings in row (b).

\paragraph{Magnitude on the final scalar.}
\method\ instead applies the magnitude loss directly to the final scalar $|\hat s|$. A near-zero field is no longer free because it is penalized by $|s|$ at every corner, while the edge-zero term drives the MLP to zero between two corners of nonzero magnitude. For a smooth field, flipping sign along the crossed edge offers the simplest fit, since keeping one sign would require a sharp bend at the crossing. Changing only the readout in the same setting, from row (c) to row (d), restores the field scale and lifts crossing accuracy to $0.86$ without any sign loss. The final model behaves similarly. Because either orientation satisfies the losses, the resulting sign is relative within each cell, serving as a local crossing indicator rather than an inside/outside label.

\paragraph{Why no explicit sign-change loss.}
Although a sign-change loss could push crossing accuracy toward one, we omit it from the final model. The scalar readout already prevents collapse on its own, so an explicit flip term is unnecessary for stability. More importantly, the premise of such a loss fails on general O-Voxel geometry, as it assumes every singly crossed anchor edge has endpoints of opposite sign and, because the three anchor edges share a corner, that one relative sign pattern holds across the whole cell. In meshes with open, non-manifold, thin, or internal sheets, a crossing need not separate inside from outside, and surfaces crossing different anchor edges of one cell can impose incompatible sign demands that an explicit flip loss would force into an artificial pattern. Finally, because the field is never contoured and connectivity comes from the separate flag head, a same-sign edge only weakens a training signal without creating a mesh error, allowing \method\ to let crossing flips emerge where the geometry supports them.

\begin{figure*}[p]
\centering
\includegraphics[width=\textwidth,height=0.92\textheight,keepaspectratio]{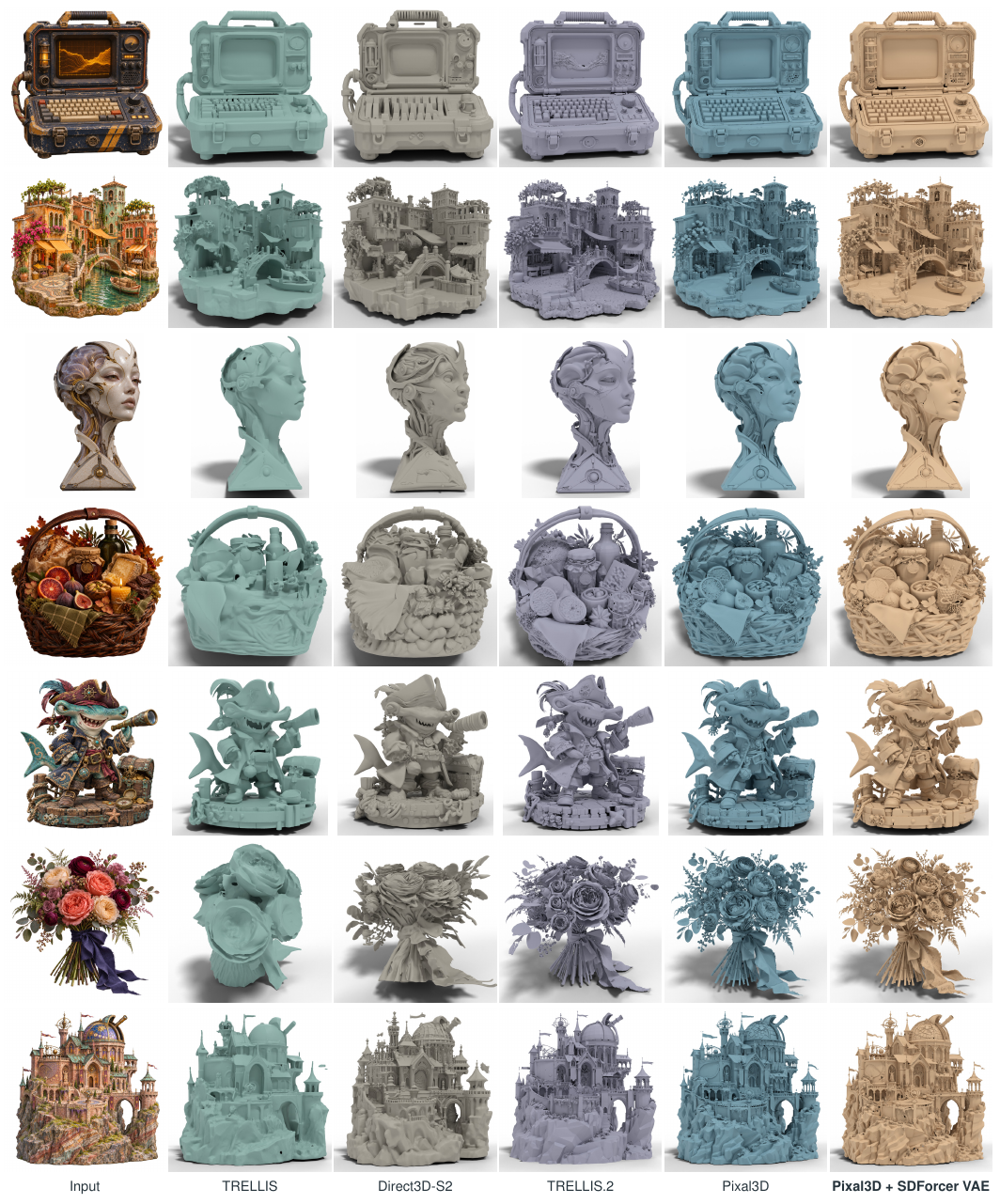}
\caption{\textbf{More qualitative comparisons of single-view 3D generation} on in-the-wild images.}
\label{fig:wild_b}
\end{figure*}

\section{Image-to-3D Generation}
\label{sec:supp_img23d}

\paragraph{Setup.}
To test whether a generator can work in the \method\ latent space, we pair Pixal3D~\cite{pixal3d}, a pixel-aligned image-to-3D model built on TRELLIS.2, with the \method\ VAE (32 channels), denoted Pixal3D + \method\ VAE. Pixal3D generates a sparse structure, then shape latents at 512 and, in a cascade, at 1024. We keep its sparse-structure stage unchanged. Its 512 shape model is fine-tuned from the official weights on \method\ latents of public 3D assets. The 1024 shape model starts from our 512 model and is fine-tuned for 5k steps on a subset of these assets. All its meshes are decoded by the \method\ decoder.

\paragraph{Protocol.}
Following Table~1 of Pixal3D, we render each generated mesh as a normal map in the input view and compare it with the ground-truth normal map in the same view. The input is one rendered image per Picked-71 shape outside the generator's training data. All methods generate at 512 and, in the cascade, at 1024, and are scored on the raw decoder mesh without post-processing. Pixal3D and Pixal3D + \method\ VAE are rendered with their own estimated cameras without ground-truth information. Because TRELLIS.2 generates in a canonical frame unrelated to the arbitrary orientation of each asset, we align it to the ground-truth orientation by registration and render it with the ground-truth camera. For evaluation, IoU compares the foreground masks, while PSNR, SSIM, and LPIPS~\cite{ssim,lpips} compare the normal images. On pixels covered by both maps, we evaluate the mean and median angular errors and the fractions of pixels within $11.25^\circ$, $22.5^\circ$, and $30^\circ$, together with Mean$_\text{B}$, the mean angular error in a 16-pixel band inside the ground-truth silhouette. Normal maps are rendered at the generation resolution of $512^2$ or $1024^2$.

\paragraph{Results.}
Quantitative comparisons are reported in Tab.~\ref{tab:img23d} and Sec.~\ref{sec:img23d} of the main paper, and Fig.~\ref{fig:wild_b} presents seven additional in-the-wild examples complementing Fig.~\ref{fig:wild_a}.

\paragraph{Note.}
Due to limited computing resources, the 1024 stage of Pixal3D + \method\ VAE is not yet fully trained, though the improvements are already clear. We will update the results and release all models as training progresses.

\section{Picked-71 and Asset Attribution}
\label{sec:supp_assets}
\begin{table*}[p]
\centering
\tiny
\setlength{\tabcolsep}{3pt}
\renewcommand{\arraystretch}{0.92}
\caption{\textbf{Sketchfab assets} used in evaluation and figures, listing each asset's title, artist, license, and model page at \texttt{https://sketchfab.com/3d-models/<id>}.}
\label{tab:assets}
\begin{tabular}{@{}llll@{}}
\toprule
Asset & Artist & License & Sketchfab id \\
\midrule
\multicolumn{4}{@{}l}{\emph{Picked-71 (evaluation)}} \\
Accordeon bisonore a decors peints vers 1860 & Alienor.org, Conseil de... & CC BY-NC-ND & \texttt{1a3a43b2ecd34e4f819d6b7406c9d77f} \\
Acropolis at Antiochia ad Cragum & Ben Kreimer & CC BY & \texttt{fa94d763e89d437e84c31d5110a3c6a4} \\
Aleksandr class archipelago frigate & Museovirasto Museiverke... & CC BY & \texttt{f82f40ca04d84a24868a453c4e3a16c2} \\
Alienware 18 Gaming Laptop & 3DHaupt & CC BY & \texttt{a64ee2ad6d664196b339972119732c23} \\
Arrau Turtle Skeleton (NHMW-ZOO-HS-1904) & Natural History Museum... & CC BY-NC & \texttt{eb70e34f13f94ce1a7aecec255af5828} \\
Blue whale skeleton & NHM\_Imaging & CC BY-NC-SA & \texttt{8502dbef80ed4aa688c13c90cb14de73} \\
Bone Swords & Vetech82 & Sketchfab Free Standard & \texttt{2baa646f163b4b838c0e6a4ab2aec105} \\
British Rail Class 08 & Jesper Landin & Sketchfab Free Standard & \texttt{739047d878d749faa7a2911663e6b3b3} \\
Castle of Consuegra (Toledo, Spain) & Global Digital Heritage... & CC BY-NC & \texttt{dd6b50b630904b569bace37e2bfaa559} \\
Caterpillar 797F Mining Truck & tpersohn & CC BY & \texttt{dZM64cBYmcGvXfIPfctL7VYthzj} \\
CC0 Forest Green Tree Frog & ffish.asia / floraZia.com & CC0 & \texttt{a9c23391171c4e1abd859b05887e00af} \\
CC0 Red Frog Crab, Ranina ranina & ffish.asia / floraZia.com & CC0 & \texttt{dfc2d31732174dbc82a84d3237783590} \\
CC0 Sprinkled Hermit Crab, D. aspersus & ffish.asia / floraZia.com & CC0 & \texttt{76004c04636e427993c713b8469b84ac} \\
CC0 Tsukushi Rose & ffish.asia / floraZia.com & CC0 & \texttt{3f54b0670e9c49d79a0d19371b03baca} \\
Children's Castle in Avdiivka & MrUnity & CC BY-NC & \texttt{57b16305879240a8ba0796bf4f86fa4b} \\
Cloud Pirates - flying boat SDC & SDC PERFORMANCETM & CC BY & \texttt{a7b14b93787b4cd6b0325d03518cc00b} \\
Cologne Cathedral & Shahriar Shahrabi & CC BY & \texttt{200bac005a2e42458e64060d9719cd06} \\
Dinosaur Skull Sculpture - Photogrammetry & Mikolaj\_Stachura & CC BY & \texttt{3d86c451d6644dae87cb118c0af02b38} \\
Dji FPV by SDC - High performance drone & SDC PERFORMANCETM & CC BY & \texttt{d471ea8c6235457b8e131842e2cf3783} \\
Elaina - The Witch's Journey(SummerWhiteDress) & ScarletJadeDream & CC BY & \texttt{216ade78547a483fa055b15dae0c4ab0} \\
Enigma machine, 1934 & Science Museum Group & CC BY-NC-SA & \texttt{c8ee76c383654e3095ea4cc9e7990274} \\
Eucalyptus lehmannii seed pod & Earth Sciences, Univers... & CC BY & \texttt{5becb95e85f344e3af35f0f03ebb765e} \\
Fantasy Character & bullpen & CC BY & \texttt{54c1cda6335141598fc1d78fe12115dc} \\
Fantasy Elf Scene & Sharon Kunne & CC BY & \texttt{329c4b91a8e4413e8896dbb1118fadc7} \\
Fantasy House (with interior) & CGMeller & CC BY-NC & \texttt{68f07f44addf4b44b137e0d2d5a9d0e4} \\
Florianne Becker Flowers & PixelAudaz & CC BY & \texttt{e9aed37c2ea746e48374acb8301261ca} \\
Four Seasons Sarcophagus (metmuseum.org) & sfsheath & CC BY & \texttt{41cb8185bcca4282bb9c99906b10ff42} \\
Gaming chair "Kiiro" & Anex & CC BY-NC & \texttt{594c5fb9a5d946ccb4546b511624455b} \\
Green iguana head vasculature - OUVC 10603 & WitmerLab at Ohio Unive... & CC BY-NC & \texttt{c8bbdea0e3954416bcc3b798d318b089} \\
Hammer Speedsculpt & eric3dee & CC BY & \texttt{3ff3afeed7814305af4302df18cbec3c} \\
Hammerhead Space Fighter & Pedro B. Goulart & CC BY & \texttt{19daeb543508430c8807edbcf27a9741} \\
Happy Hours - Salmon Beach Boat, New Brunswick & Air Digital & CC BY & \texttt{4e05e17f154f40158e2dd2b32bba75df} \\
Iron Hand - Prosthetic Arm & Skokloster Castle (Skok... & CC BY & \texttt{47a48a615ab949c3a87e1f65258f198b} \\
Japanese Zero plane wreck & thehydrous & CC BY & \texttt{8848c1c371a643aa95246927107ce7d3} \\
Krakow's bed & Virtual Museums of Maop... & CC0 & \texttt{d400b997c8554d43b91bf8bcd8048948} \\
KV-2 heavy tank 1940 & Comrade1280 & CC BY & \texttt{ba8b84d78c0a42038cf2eaa4210ef296} \\
LB-Works Ferrari F40 | www.vecarz.com & vecarz & CC BY-NC-SA & \texttt{011cad3526e945799d6e98dde6390182} \\
Little Witch Academia & qnaman & CC BY & \texttt{52d2cafc27c1440c987764294a89d2eb} \\
Long-spine Porcupinefish & RISD Nature Lab & CC BY & \texttt{79b46383e9a14fd6ab83cbbc31a2ab16} \\
Longboat & ikreinin & CC BY & \texttt{74e181fdd13c4189b7c6ac6767fda2e0} \\
Lumen 64 || Computer & dark\_igorek & CC BY & \texttt{29bb034488474b79a21cdada562a060f} \\
Machine a fabriquer les bouteilles & Alienor.org, Conseil de... & CC BY-NC-ND & \texttt{a4191653dd4a44078b0dfffb4c564e1a} \\
Marquetry table & Virtual Museums of Maop... & CC BY & \texttt{689d68be94b24799b588fd0936b5ddc0} \\
Mclaren MP4 27 - PBR & Maxence Leret d'Aubigny & CC BY & \texttt{2ae85115ccb5404eaa5fce6fe5e5744b} \\
Memorial sculptures in Salaspils & Viesturs Dille & CC BY & \texttt{3a3e914f9a99402fb70fd7da3f388983} \\
Mieczysaw Karowiczs camera & Virtual Museums of Maop... & CC0 & \texttt{e6a0f386c62a4b5a932dac9b26dbbf2a} \\
Mimic Treasure Chest Monster Creature & Pigcraft & CC BY & \texttt{aa9d4ffa4d204adeb2bcdca1182c05d8} \\
Mock Helicopter Crash Scene & Skydio & CC BY & \texttt{a9691d3134f04b63bfe57159965d22eb} \\
Mushroom Fields & d880 & CC BY-SA & \texttt{d82116fc9aea4b22813c276bc4599bdc} \\
Orchid flower & Lassi Kaukonen & CC BY & \texttt{75d19624c0d04b65975e011a04ae77a0} \\
Sailing Ship Model & Andrea Spognetta (Spogna) & CC BY-NC & \texttt{ac65e0168e8c423db9c9fdc71397c84e} \\
Ship of the line, c. 1700 | Linjeskepp, ca... & SWEDISH NATIONAL MUSEUM... & CC BY & \texttt{3afea352a40045b0a638c9900f669ed4} \\
Small Triptych Deesis & Virtual Museums of Maop... & CC BY & \texttt{e46fe9f109474c318eca6b212c5fe5fa} \\
Soldier Full Tactical Gear (LowPolyGameReady) & DanlyVostok & CC BY & \texttt{850593a8c7114c188395ba1849a66eb9} \\
Speed Graphic Camera & Virtual Museums of Maop... & CC0 & \texttt{9fc8d24cb5364406afcb95eaa78b7999} \\
St Pancras New Church Crypt & artfletch & CC BY & \texttt{85c68a9125f946af8f5102bb426e2f86} \\
Statue of Liberty & Maurice Svay & CC BY & \texttt{c461ed8724424ad99500fd058a0ab082} \\
Statue of Ramesses III & Abby Gancz & CC BY & \texttt{dec51e9168814cd38982e9f0d165de80} \\
Steam powered gatling gun sentry & Osho & CC BY & \texttt{df854e802f7c49af8bccd5c60206a2d9} \\
The Orange Tree & Shahriar Shahrabi & CC BY & \texttt{f707a44b4d484f3b948c84feca6dd98b} \\
The Wizard's Chair & SilkevdSmissen & CC BY-NC-ND & \texttt{9aea3b516d3e4e169710049b32282670} \\
Tree of Life & Andre Bond Sr. & CC BY & \texttt{9b8ea483e1c94d86b6361483f3d37ed7} \\
Vado Lancero Neoclassical Bridge (Alameda) & Global Digital Heritage... & CC BY-NC & \texttt{55f55a64f42c4b0db0e8aca33287cc74} \\
Venice Mask & DailyArt & CC BY-NC & \texttt{4aace12762ee44cf97d934a6ced12e65} \\
viking & vitaliy-savenko & CC BY & \texttt{573c7159424e48deab89214416798fbc} \\
Viking Shield Copper & YNIT & CC BY & \texttt{f2d826e6d3a3440c8f4bbfdfdf7c5364} \\
Violin & Virtual Museums of Maop... & CC0 & \texttt{a784af0713a643b19ffcf65194bc0fbf} \\
Visible Interactive Human - Exploding skull & WitmerLab at Ohio Unive... & CC BY-NC-ND & \texttt{252887e2e755427c90d9e3d0c6d3025f} \\
Wheat & DigitalFlow & CC BY & \texttt{22fc307dabed485e8a53b6a3543842f8} \\
Wooden Dragon & jschmidtcreaform & CC BY & \texttt{5b4a38aa90bd4dd08832c2b6df16b9e3} \\
Zonnedrucker (Biotronican Solar Farm Printer) & Glen Johnson & CC BY & \texttt{bcc02461c76a494a8db01588f5318ddb} \\
\midrule
\multicolumn{4}{@{}l}{\emph{Shown in Fig.~\ref{fig:gallery} only}} \\
Purple music & Moon & CC BY & \texttt{0302fbca6ac745bc8db2a6248c21438a} \\
\bottomrule
\end{tabular}
\end{table*}

Picked-71 consists of 71 featured (staff-picked) downloadable Sketchfab assets with 50k to 4M faces from ten categories, chosen with a preference for complex geometry. None of them appears in our training data (checked by Sketchfab id).

Picked-71 and the figures use Sketchfab assets under the licenses chosen by their artists, mostly Creative Commons (CC BY, along with CC BY-SA, CC BY-NC, CC BY-NC-SA, CC BY-NC-ND, and CC0) or the Sketchfab Free Standard license. Table~\ref{tab:assets} lists every such asset with its artist, license, and model page. Toys4k-PBR is the Toys4k test set~\cite{toys4k} used by TRELLIS.2~\cite{trellis2}, whose objects are distributed with that dataset.

\end{document}